\documentclass[letterpaper]{article} %
\usepackage[preprint]{aaai2027}  %
\usepackage[hyphens]{url}  %
\usepackage{graphicx} %
\usepackage{natbib}  %
\usepackage{caption} %
\usepackage{booktabs}
\usepackage{amsmath}
\usepackage{amssymb}
\usepackage{multirow}
\usepackage{listings}
\DeclareCaptionStyle{ruled}{labelfont=normalfont,labelsep=colon,strut=off} %
\newcommand{\ci}[2]{\,[#1,\,#2]}

\newcommand{\plainp}{\textsc{Plain}}
\newcommand{\chatp}{\textsc{Chat}}

\title{When RLVR Sharpens and SFT Expands: Reliability, Coverage, and Boundaries in Small Math Models}
\author{
    Tusher Bhomik,
    Soumik Bhattacharjee
}
\affiliations{
    Department of Computer Science and Engineering,\\
    Bangladesh University of Engineering and Technology (BUET), Dhaka, Bangladesh
}

\begin{document}
\raggedbottom

\maketitle

\begin{abstract}
When reinforcement learning (RL) raises a language model's math accuracy, has the model learned to solve new problems, or does it only solve familiar ones more often? The answer decides what RL can be trusted to add. We separate the two by sampling up to 64 answers per problem. \emph{Reliability} is the accuracy of a single answer; \emph{coverage} is the chance that at least one answer is correct. We compare supervised fine-tuning (SFT), three RL algorithms, and SFT followed by RL on two small Qwen base models, always testing with the same plain prompt. This matters because the chat prompt used in training lowers the Qwen2.5-Math-1.5B base model from 61.5\% to 34.8\% on MATH-500 and makes RL gains look 25--28 points large. Under the plain prompt, RL on this model raises reliability by 0.7--3.1 points, while coverage stays within 0.6 points of the base model's 93.2\%. The gains concentrate on problems that the base model already solves some of the time. SFT depends on its training solutions. Long worked solutions from NuminaMath raise coverage by 2.4 points on MATH-500 and 4.8 points on OlympiadBench, whereas short solutions from MATH cut reliability by 14.9 points without a detected coverage gain. The pattern is not universal: on Qwen3-1.7B-Base, GRPO raises coverage by 2.2 points in two separate runs. Changing only the random seeds or the GPU type moves accuracy by 1--2 points, about as much as changing the RL algorithm. We recommend reporting coverage, a shared test prompt, and repeated runs next to single-answer accuracy.
\end{abstract}

\section{Introduction}
\label{sec:intro}

Reinforcement learning with verifiable rewards (RLVR) trains a language model on problems whose answers can be checked automatically and rewards it for correct answers. Since DeepSeek-R1~\citep{guo2025deepseekr1}, it has become a common way to improve mathematical reasoning. Popular algorithms include group relative policy optimization (GRPO)~\citep{shao2024deepseekmath}, Dr.~GRPO~\citep{liu2025understanding}, RLOO~\citep{ahmadian2024back}, and DAPO~\citep{yu2025dapo}. Progress is usually reported as the accuracy of one sampled answer per problem.

That number can rise for two different reasons. Suppose the base model solves a problem in 20 of 64 attempts. If training raises this to 40, the model has become more \emph{reliable} on a problem it could already solve. If instead a problem goes from 0 correct attempts to a few, the model's \emph{coverage} has grown: it now reaches solutions that did not appear before within the same number of tries. The difference matters in practice. Users who sample one answer benefit from reliability. Users who sample many answers and check them benefit mainly from coverage, and so does any claim that RL teaches new abilities. We measure both with pass@$k$, the chance that at least one of $k$ answers is correct. A gain that appears at $k=1$ and vanishes at large $k$ points to reliability~\citep{yue2025does}.

The test prompt can hide this distinction. RL pipelines often wrap each problem in a \emph{chat template}, the special markers that separate the turns of a conversation. Base models were not trained to hold conversations, and the template can derail them. On Qwen2.5-Math-1.5B~\citep{yang2024qwen25math}, it lowers MATH-500 accuracy by 26.75 points relative to a plain prompt, in line with earlier reports~\citep{liu2025understanding}. If the trained model is compared with this weakened base model, much of the measured gain is recovery from the template.

\begin{figure*}[t]
\centering
\includegraphics[width=\textwidth]{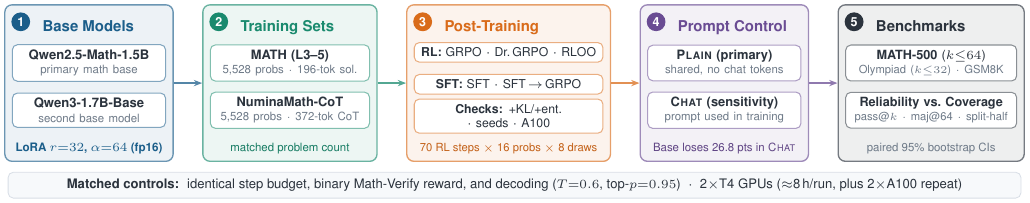}
\caption{Study design. (1)~Two Qwen base models, each adapted with rank-32 LoRA. (2)~Two training sets with the same number of problems but different solution styles. (3)~SFT, three RL algorithms, and SFT followed by GRPO, plus repeats that vary the seed, the GPU type, and light regularization. (4)~Every model is tested with the same \plainp{} prompt; the \chatp{} prompt used in training is a second check. (5)~Reliability is accuracy per answer; coverage is the chance of at least one correct answer in 64 tries (MATH-500) or 32 tries (OlympiadBench).}
\label{fig:overview}
\end{figure*}

We therefore compare training methods under one shared prompt, one grader, and one RL budget (Figure~\ref{fig:overview}). Our four findings are:
\begin{itemize}
\item \textbf{RL makes Qwen2.5-Math-1.5B more reliable without a detected change in coverage.} Seven RL runs raise pass@1 by 0.7--3.1 points, and pass@64 stays within 0.6 points of the base model. The gains are largest on problems that the base model solves some of the time. A run trained and tested with the same plain prompt shows the same pattern (Sections~\ref{sec:passk} and~\ref{sec:where}).
\item \textbf{SFT can raise coverage, but only with suitable solutions.} Long NuminaMath solutions raise coverage on MATH-500 and OlympiadBench. Short MATH solutions sharply lower reliability. Whether SFT or RL looks better therefore depends on the SFT data (Section~\ref{sec:sft}).
\item \textbf{The result depends on the base model.} On Qwen3-1.7B-Base, the same RL recipe gives larger reliability gains, and GRPO also raises pass@64 by 2.2 points (Section~\ref{sec:qwen3}).
\item \textbf{Differences of 1--2 points between single runs are not conclusive.} Changing only the random seeds or the GPU type moves accuracy by that much (Section~\ref{sec:noise}).
\end{itemize}
Earlier work has already shown that RL gains can shrink as $k$ grows, that SFT can keep an advantage at large $k$, and that chat templates can distort comparisons (Section~\ref{sec:related}). We add three things: a comparison of two kinds of SFT solutions under one shared prompt, an analysis of where the gains fall that avoids a common selection bias, and a direct look at how much seeds and hardware move the results.

\section{Study Design}
\label{sec:setup}

\subsection{Models, Data, and Training}
\label{sec:methods}

\paragraph{Models.} Our main model is Qwen2.5-Math-1.5B~\citep{yang2024qwen25math}, a base model trained on mathematical text and widely used in RL studies. Qwen3-1.7B-Base~\citep{qwen3report}, a general model of similar size, tests whether the findings depend on that choice. We train rank-32 LoRA adapters~\citep{hu2022lora}, small sets of added weights that make training possible on two T4 GPUs in about 8 hours per RL run (Appendix~\ref{app:compute}), using verl~\citep{sheng2024hybridflow} and vLLM~\citep{kwon2023vllm}.

\paragraph{Training data.} We use two sets of 5,528 problems (Table~\ref{tab:datashape}). The \emph{MATH} set contains the level 3--5 training problems of MATH~\citep{hendrycks2021math} with short human-written solutions (median 196 tokens). The \emph{NuminaMath} set is drawn from NuminaMath-CoT~\citep{numinamath2024} and has longer step-by-step solutions that were reformatted by a stronger model (median 372 tokens). We removed NuminaMath problems derived from MATH or GSM8K and any problem sharing 13 consecutive words with our MATH-500 or GSM8K test problems (Appendix~\ref{app:data} counts what was removed).

\begin{table}[t]
\centering
\small
\begin{tabular}{@{}lrr@{}}
\toprule
Dataset property & MATH & NuminaMath \\
\midrule
Problems (matched for RL) & 5,528 & 5,528 \\
Used for SFT ($\le$1,024 tokens) & 5,401 & 5,528 \\
Problem tokens (median) & 54 & 60 \\
Solution tokens (median / mean) & 196 / 263 & 372 / 413 \\
Total SFT tokens (all) & 1.87M & 2.84M \\
Integer / fraction answers & 60\% / 19\% & 48\% / 22\% \\
\bottomrule
\end{tabular}
\caption{The two training sets. They have the same number of problems but differ in problem source, solution style, and amount of solution text.}
\label{tab:datashape}
\end{table}

\paragraph{Training methods.} SFT learns to reproduce the reference solutions for two passes over the data. RL never sees those solutions. In each of 70 steps it samples 8 answers to each of 16 problems and gives reward 1 if the last boxed answer matches the reference and 0 otherwise; Math-Verify checks mathematical equivalence~\citep{mathverify}. GRPO, Dr.~GRPO, and RLOO differ only in how they normalize these rewards and average the loss (Appendix~\ref{app:algorithms}). SFT$\to$GRPO starts RL from the SFT model. Training uses the \chatp{} prompt unless noted. For each base model, we also train one GRPO run with the \plainp{} prompt. Appendix~\ref{app:dynamics} shows the training curves, and Appendix~\ref{app:failed} lists the checks we ran on the training code.

\subsection{Tests and the Shared Prompt}
\label{sec:prompt}

We test on three benchmarks. MATH-500~\citep{lightman2023verify} is the standard 500-problem test for this line of work. GSM8K~\citep{cobbe2021gsm8k} contains easier school problems. OlympiadBench~\citep{he2024olympiadbench} contains harder competition problems, of which we use the 578 text-only ones with a single answer. For coverage we sample 64 answers per problem on MATH-500 and 32 on OlympiadBench. All tests use temperature 0.6, top-$p$ 0.95, and at most 2,048 tokens.

The \chatp{} prompt is the usual Qwen chat template, with the instruction to box the answer in the system message and the problem in the user message. The \plainp{} prompt is the problem followed by the same instruction, with no chat markers. Appendix~\ref{app:prompts} gives both strings.

\begin{table}[t]
\centering
\small
\setlength{\tabcolsep}{3pt}
\begin{tabular}{@{}lrrl@{}}
\toprule
Model & \chatp{} & \plainp{} & \plainp{} $-$ Base \plainp{} \\
\midrule
Base & 34.8 & 61.5 & reference \\
GRPO, seed 0 & 61.9 & 61.6 & $+0.1$\ci{-1.4}{+1.6} \\
GRPO, seed 1 & 60.1 & 61.4 & $-0.1$\ci{-1.7}{+1.4} \\
Dr.~GRPO & 63.2 & 63.0 & $+1.6$\ci{-0.1}{+3.1} \\
RLOO & 61.6 & 62.6 & $+1.1$\ci{-0.3}{+2.5} \\
GRPO, \plainp-trained & 39.1 & 62.1 & $+0.6$\ci{-1.1}{+2.2} \\
SFT (MATH) & 44.0 & 45.1 & $-16.4$\ci{-19.3}{-13.6} \\
SFT (Numina) & 66.2 & 63.5 & $+2.0$\ci{-0.6}{+4.8} \\
SFT$\to$GRPO (Numina) & \textbf{69.2} & \textbf{66.0} & \textbf{$+$4.5}\ci{+1.8}{+7.2} \\
\bottomrule
\end{tabular}
\caption{The test prompt changes the conclusion (Qwen2.5-Math-1.5B, MATH-500, mean accuracy over 4 answers, \%; best per column in \textbf{bold}). Models were trained with \chatp{} unless noted. Brackets are paired 95\% intervals. GSM8K and further runs are in Appendix~\ref{app:prompts}.}
\label{tab:prompt}
\end{table}

Table~\ref{tab:prompt} shows why the prompt must be controlled. Under \chatp{}, the base model reaches the length limit on 35.5\% of its answers, often after drifting into new problems or web-page text; under \plainp{} this falls to 3\%. The four RL runs trained on MATH with \chatp{} appear to gain 25--28 points under \chatp{}, but only $-0.1$ to $+1.6$ points under \plainp{}, where all four intervals include zero. We therefore use \plainp{} for our main comparisons.

This choice has a cost. A model trained with \chatp{} may show less of what it learned when it is tested with \plainp{}. We therefore add a GRPO run trained with \plainp{}. It keeps the test prompt fixed and changes the training prompt, so it shows how much the results depend on the training prompt.

\subsection{Measures and Uncertainty}
\label{sec:metrics}

Let $c_x$ be the number of correct answers among $n$ sampled answers to problem $x$. We estimate pass@$k$ with the standard unbiased formula~\citep{chen2021codex}:
\begin{equation}
\mathrm{pass@}k=\mathbb{E}_{x}\!\left[1-\binom{n-c_x}{k}\Big/\binom{n}{k}\right].
\label{eq:passk}
\end{equation}
The fraction is the chance that $k$ answers drawn from the $n$ sampled ones are all wrong, and $\mathbb{E}_x$ averages over problems. Pass@1 is the average accuracy of one answer, our measure of reliability. Pass@$k$ at the largest $k$ is our measure of coverage. Coverage is always relative to the number of tries: a problem with no correct answer in 64 tries may still be solvable with more. We also report maj@$k$, the accuracy of the most common of $k$ answers~\citep{wang2023selfconsistency}, and avg@4, the mean accuracy over 4 answers. Avg@4 and pass@1 estimate the same quantity from different numbers of answers, which is why the base model scores 61.5\% in one and 59.8\% in the other.

Brackets show 95\% intervals from bootstrap resampling of the test problems (2,000 resamples, or 4,000 for some comparisons with 4 answers). Both models in a comparison are always resampled on the same problems. These intervals describe uncertainty about the problems, not about retraining the model, which Section~\ref{sec:noise} examines separately. We report many comparisons and do not correct for their number, so an interval that barely excludes zero is weak evidence. Appendix~\ref{app:stats} gives the full procedures.

\section{Results}
\label{sec:results}

\begin{table*}[t]
\centering
\small
\setlength{\tabcolsep}{2.5pt}
\begin{tabular}{@{}lllllll@{}}
\toprule
& & \multicolumn{3}{c}{MATH-500, 64 answers} & \multicolumn{2}{c}{OlympiadBench, 32 answers} \\
\cmidrule(lr){3-5}\cmidrule(lr){6-7}
Base model & Method & pass@1 & pass@4 & pass@64 & pass@1 & pass@32 \\
\midrule
\multirow{6}{*}{Qwen2.5-Math-1.5B} & GRPO & $+1.8$\ci{+1.3}{+2.3} & $+0.9$\ci{+0.4}{+1.4} & $0.0$\ci{-1.0}{+1.0} & $+0.5$\ci{0.0}{+1.0} & $+1.4$\ci{-0.5}{+3.5} \\
& Dr.~GRPO & $+2.4$\ci{+1.9}{+3.0} & $+1.0$\ci{+0.5}{+1.5} & $+0.6$\ci{-0.6}{+1.8} & \textbf{$+$0.7}\ci{+0.3}{+1.2} & $+1.0$\ci{-1.0}{+3.3} \\
& RLOO & $+1.3$\ci{+0.8}{+1.7} & $+0.5$\ci{0.0}{+0.9} & $0.0$\ci{-1.0}{+1.0} & $+0.4$\ci{0.0}{+0.9} & $+0.5$\ci{-1.4}{+2.6} \\
& GRPO + KL & $+1.1$\ci{+0.7}{+1.5} & $+0.5$\ci{+0.1}{+0.9} & $-0.4$\ci{-1.4}{+0.6} & $+0.4$\ci{-0.0}{+0.8} & $+1.2$\ci{-0.9}{+3.5} \\
& GRPO (Numina) & $+0.7$\ci{+0.5}{+1.0} & $+0.4$\ci{+0.1}{+0.7} & $0.0$\ci{-1.2}{+1.2} & $+0.4$\ci{+0.1}{+0.7} & $+1.7$\ci{0.0}{+3.5} \\
& GRPO, \plainp-trained & $+3.1$\ci{+2.5}{+3.7} & $+1.4$\ci{+0.8}{+1.9} & $+0.4$\ci{-0.6}{+1.6} & not run & not run \\
\midrule
\multirow{4}{*}{\shortstack[l]{Qwen2.5-Math-1.5B,\\external solutions}} & SFT (Numina) & $+4.6$\ci{+2.9}{+6.5} & $+2.5$\ci{+1.0}{+4.2} & $+2.4$\ci{+0.8}{+4.2} & $-2.5$\ci{-3.9}{-1.2} & $+4.8$\ci{+1.9}{+8.0} \\
& SFT$\to$GRPO, seed 0 & $+6.7$\ci{+4.9}{+8.4} & $+3.5$\ci{+1.9}{+5.1} & \textbf{$+$3.2}\ci{+1.6}{+5.0} & $-0.6$\ci{-1.9}{+0.8} & \textbf{$+$5.7}\ci{+2.8}{+8.7} \\
& SFT$\to$GRPO, seed 1 & \textbf{$+$7.3}\ci{+5.7}{+9.1} & \textbf{$+$3.6}\ci{+2.2}{+5.1} & $+2.4$\ci{+0.8}{+4.2} & $+0.6$\ci{-0.8}{+1.9} & $+4.7$\ci{+1.7}{+7.6} \\
& RL stage alone (seed 0) & $+2.1$\ci{+1.6}{+2.5} & $+0.9$\ci{+0.5}{+1.4} & $+0.8$\ci{-0.6}{+2.2} & $+2.0$\ci{+1.4}{+2.6} & $+0.9$\ci{-1.4}{+3.1} \\
\midrule
\multirow{3}{*}{Qwen3-1.7B-Base} & GRPO & $+4.2$\ci{+3.5}{+4.8} & $+1.3$\ci{+0.7}{+1.9} & \textbf{$+$2.2}\ci{+0.6}{+4.0} & $+2.9$\ci{+2.3}{+3.6} & \textbf{$+$2.8}\ci{+0.2}{+5.4} \\
& Dr.~GRPO & \textbf{$+$4.8}\ci{+4.1}{+5.5} & \textbf{$+$1.9}\ci{+1.2}{+2.6} & $+1.4$\ci{-0.4}{+3.2} & \textbf{$+$3.0}\ci{+2.4}{+3.7} & $+2.6$\ci{0.0}{+5.2} \\
& RLOO & $+4.1$\ci{+3.4}{+4.7} & $+1.4$\ci{+0.8}{+2.1} & $+0.4$\ci{-1.2}{+2.2} & $+2.4$\ci{+1.8}{+3.1} & $+2.2$\ci{-0.3}{+4.8} \\
\bottomrule
\end{tabular}
\caption{Change in pass@$k$ relative to the base model (percentage points, \plainp{} prompt, paired 95\% intervals). Pass@1 measures reliability; the largest $k$ measures coverage. \textbf{Bold}: largest gain of a full model per base model among intervals that exclude zero. Models were trained with \chatp{} unless noted. Base scores at pass@1/4/64 on MATH-500 are 59.8/79.7/93.2 (Qwen2.5-Math) and 60.0/77.7/92.2 (Qwen3); at pass@1/32 on OlympiadBench they are 30.5/62.8 and 25.3/60.4. ``RL stage alone'' is SFT$\to$GRPO minus SFT.}
\label{tab:passk}
\end{table*}

\begin{figure*}[t]
\centering
\includegraphics[width=\textwidth]{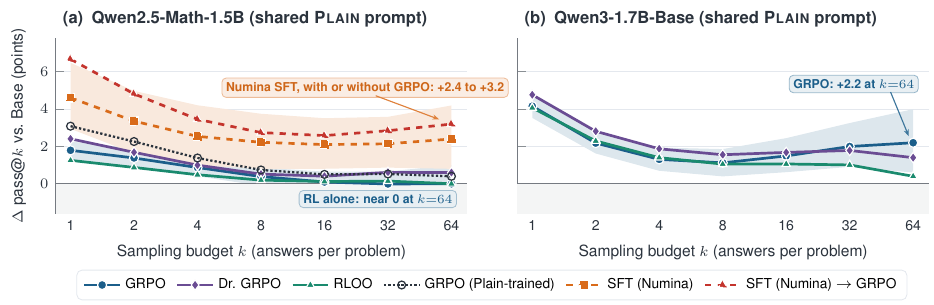}
\caption{Change in pass@$k$ relative to the base model as more answers are sampled (MATH-500, \plainp{}). Bands are paired 95\% intervals for one run per group. (a)~Qwen2.5-Math-1.5B: gains from RL shrink to about zero by $k=64$, while SFT on NuminaMath stays above zero. (b)~Qwen3-1.7B-Base: gains from RL also shrink, but GRPO keeps $+2.2$ points at $k=64$.}
\label{fig:coverage}
\end{figure*}

\subsection{RL Raises Reliability, Not Coverage, on Qwen2.5-Math}
\label{sec:passk}

With 64 answers per problem, small gains become measurable. Table~\ref{tab:passk} and Figure~\ref{fig:coverage}a show that every RL run improves pass@1 and that the improvement fades as $k$ grows. The runs trained with \chatp{} gain 0.7--2.4 points at pass@1. At pass@64 they score 92.8--93.8\%, against 93.2\% for the base model, and every interval includes zero. A second GRPO seed gives $+1.1$\ci{+0.7}{+1.4} at pass@1 and $0.0$\ci{-0.8}{+0.8} at pass@64. Appendix~\ref{app:passk} gives absolute scores at every $k$ and by difficulty. With intervals about one point wide on each side, we cannot rule out small changes in coverage.

\paragraph{The pattern also holds when the training and test prompts match.} The run trained and tested with \plainp{} gains more at pass@1, $+3.1$\ci{+2.5}{+3.7}, which is 1.3 points\ci{+0.9}{+1.7} above the matching \chatp{} run. This suggests that the training prompt matters for reliability. Coverage still shows no clear change ($+0.4$\ci{-0.6}{+1.6}). This control is one seed.

\paragraph{Individual problems tell the same story.} The base model and GRPO each solve 466 of the 500 problems at least once in 64 tries; GRPO gains three problems and loses three. No problem moves from rarely solved (at most 3 of 64) to usually solved (at least 32 of 64) for GRPO, Dr.~GRPO, or the \plainp{}-trained run. Under the \chatp{} test prompt, 16 problems seem to make this jump, because the base model's answers were derailed (Appendix~\ref{app:perproblem}).

\begin{figure*}[t]
\centering
\includegraphics[width=\textwidth]{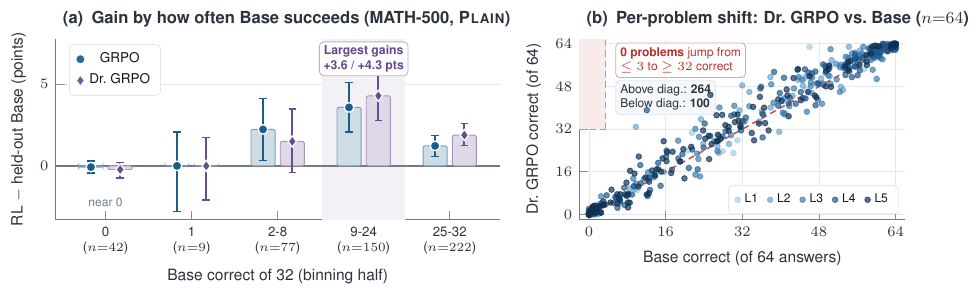}
\caption{Where RL helps (Qwen2.5-Math-1.5B, MATH-500, \plainp{}). (a)~Gain over the base model, with problems grouped by how often the base model solved them in a separate set of 32 answers (95\% intervals). (b)~Correct answers out of 64 for each problem, Dr.~GRPO against the base model; color shows difficulty level. No problem moves from at most 3 correct answers to at least 32.}
\label{fig:splithalf}
\end{figure*}

\subsection{Gains Fall on Problems the Base Model Sometimes Solves}
\label{sec:where}

If RL mainly improves reliability, it should help most on problems that the base model already solves some of the time. Checking this needs care. If the same answers are used both to group problems and to score the base model, problems with a lucky or unlucky base score end up in the wrong group and create false gains or losses. We avoid this by splitting the base model's 64 answers in half. The first 32 answers assign each problem to a group, and the other 32 provide the score to compare with.

Figure~\ref{fig:splithalf}a shows the result. On problems that the base model never solved in the first half, the change is close to zero ($-0.1$ points for GRPO and $-0.2$ for Dr.~GRPO). The largest gains are on problems solved 9--24 times out of 32: $+3.6$\ci{+2.1}{+5.1} for GRPO and $+4.3$\ci{+2.8}{+5.9} for Dr.~GRPO. On problems that are already easy, gains fall to 1.2 and 1.9 points. For both algorithms, the 9--24 group again gains most when the two halves swap roles (Appendix~\ref{app:perproblem}). The \plainp{}-trained run also peaks there ($+5.3$\ci{+3.7}{+6.9}). Across all seven RL runs on this model and both ways of splitting the answers, this group gains most in 12 of 14 cases; the two exceptions are led by the group of problems solved exactly once, which has only nine problems. The four RL runs on Qwen3-1.7B-Base peak in the same group in all eight cases.

\begin{table}[t]
\centering
\small
\setlength{\tabcolsep}{3.2pt}
\begin{tabular}{@{}lrrrrr@{}}
\toprule
Model & pass@1 & maj@64 & pass@64 & Distinct & Top share \\
\midrule
Base & 59.8 & 77.8 & 93.2 & 11.0 & 65\% \\
GRPO & 61.6 & 78.8 & 93.2 & 10.6 & 67\% \\
Dr.~GRPO & 62.2 & 79.2 & 93.8 & 10.3 & 67\% \\
\bottomrule
\end{tabular}
\caption{Majority vote and answer diversity (Qwen2.5-Math-1.5B, MATH-500, 64 answers, \plainp{}, \%). Maj@64 is the accuracy of the most common answer. ``Distinct'' is the mean number of different final answers per problem; ``Top share'' is the share of the most common one.}
\label{tab:majdiv}
\end{table}

Majority voting puts the size of these gains in context (Table~\ref{tab:majdiv}). Sampling 64 answers from the untrained base model and taking the most common one already gives 77.8\%. GRPO and Dr.~GRPO, trained with \chatp{}, raise single-answer accuracy to about 62\%, closing only 10--13\% of the 18-point gap between one base answer and the base model's vote. RL also has little effect on the variety of answers: the number of distinct final answers per problem falls from 11.0 to 10.3--10.6.

\subsection{SFT Can Raise Coverage, Depending on Its Solutions}
\label{sec:sft}

\paragraph{Long solutions raise coverage.} SFT on NuminaMath raises pass@64 on MATH-500 from 93.2\% to 95.6\% ($+2.4$\ci{+0.8}{+4.2}). It solves 15 problems that the base model never solved in 64 tries and loses 3. GRPO on the same problems, without access to the solutions, leaves pass@64 unchanged, 2.4 points below SFT\ci{+0.6}{+4.2}. On OlympiadBench, this SFT model is \emph{less} reliable than the base model ($-2.5$ points at pass@1) but has higher coverage ($+4.8$\ci{+1.9}{+8.0} at pass@32; Figure~\ref{fig:olympiad}a). Single-answer accuracy alone would have hidden this benefit.

\paragraph{RL after SFT adds reliability.} Continuing with GRPO adds $+2.1$\ci{+1.6}{+2.5} points at pass@1 on MATH-500 and $+2.0$\ci{+1.4}{+2.6} on OlympiadBench. Its effect on coverage is unresolved ($+0.8$\ci{-0.6}{+2.2} and $+0.9$\ci{-1.4}{+3.1}). A second RL seed on MATH-500 adds 2.7 points at pass@1 and none at pass@64. SFT followed by GRPO gives our best MATH-500 results in both respects: 6.7--7.3 points above the base model at pass@1 and 2.4--3.2 points at pass@64.

\begin{figure*}[t]
\centering
\includegraphics[width=\textwidth]{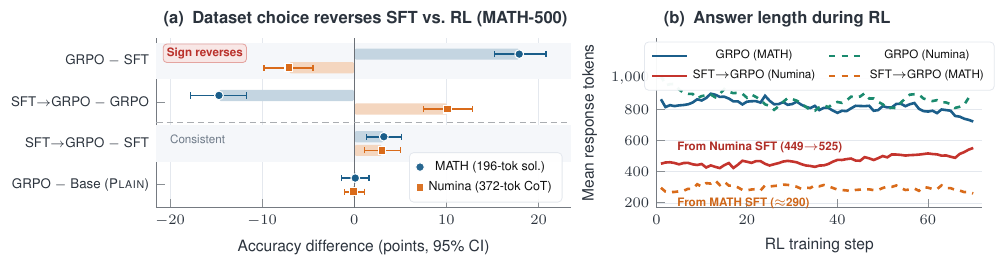}
\caption{The training solutions decide whether SFT or RL looks better (Qwen2.5-Math-1.5B). (a)~Differences in MATH-500 accuracy over 4 answers (\chatp{} unless noted, 95\% intervals). The two upper contrasts change sign between the training sets. SFT$\to$GRPO minus SFT stays positive, and GRPO minus Base is unresolved on both. (b)~Mean answer length during RL (5-step moving average).}
\label{fig:reversal}
\end{figure*}

\paragraph{Short solutions do the opposite.} SFT on MATH lowers pass@1 on MATH-500 by 14.9 points\ci{-17.0}{-12.9}, with no detected change at pass@64 ($-0.6$\ci{-2.8}{+1.6}). As a result, the ranking of SFT and RL depends on the training set. On MATH, GRPO beats SFT by 16.7 points at pass@1\ci{+14.7}{+18.8}. On NuminaMath, SFT beats GRPO by 3.9 points\ci{+2.2}{+5.7}. Figure~\ref{fig:reversal}a shows the same reversal under \chatp{} with 4 answers per problem. With only 4 answers under \plainp{}, the NuminaMath difference points the same way but is not resolved (2.1 points\ci{-0.6}{+4.8}).

\paragraph{What we can and cannot conclude.} Answer length offers one possible explanation. RL that starts from the MATH SFT model keeps writing answers of about 290 tokens, and its reward stays low. RL that starts from the NuminaMath SFT model lengthens its answers from 449 to 525 tokens (Figure~\ref{fig:reversal}b). However, the two training sets also differ in problem source and amount of text (Table~\ref{tab:datashape}), so our experiment cannot say which difference matters. NuminaMath solutions were also reformatted by a stronger model, so this form of SFT passes on some of that model's knowledge. Appendix~\ref{app:sftdata} gives the full comparison.

\subsection{A Second Base Model Behaves Differently}
\label{sec:qwen3}

On Qwen3-1.7B-Base, the chat template costs only 4.0 points, and RL helps more. GRPO, Dr.~GRPO, and RLOO raise pass@1 by 4.1--4.8 points on MATH-500 and 2.4--3.0 points on OlympiadBench (Table~\ref{tab:passk}).

The gains again shrink as $k$ grows (Figure~\ref{fig:coverage}b), but not always to zero. GRPO raises pass@64 by $+2.2$\ci{+0.6}{+4.0}. A separate GRPO run trained with \plainp{} gives $+2.2$\ci{+0.4}{+4.2}, so the gain does not rest on one run or one training prompt. The changes for Dr.~GRPO ($+1.4$\ci{-0.4}{+3.2}) and RLOO ($+0.4$\ci{-1.2}{+2.2}) are unresolved. On OlympiadBench, GRPO gains $+2.8$ points at pass@32, with an interval that only just excludes zero\ci{+0.2}{+5.4}. The new solutions are rare events: on MATH-500, GRPO solves 15 problems that the base model never solved and loses 4, and each new problem is solved in at most 4 of 64 tries.

The contrast between the two base models is clear for reliability and uncertain for coverage. Averaged over the three algorithms, the pass@1 gain is 2.5 points larger on Qwen3\ci{+1.8}{+3.3}, while the difference at pass@64 is not resolved ($+1.1$\ci{-0.3}{+2.6}).

The SFT results on Qwen3 add a caution. SFT on NuminaMath again raises pass@64 on MATH-500, by $+2.2$\ci{+0.4}{+4.0}, but here it lowers pass@1 by 3.4 points. On OlympiadBench its coverage gain is unresolved ($+0.7$\ci{-1.9}{+3.3}). SFT on MATH lowers coverage on both benchmarks, by 4.6 and 9.3 points. SFT is therefore not a general way to raise coverage.

\subsection{Transfer to Other Benchmarks}
\label{sec:transfer}

\paragraph{OlympiadBench.} The Qwen2.5-Math base model solves 62.8\% of these problems within 32 tries, so there is ample room to improve. RL alone adds little: 0.4--0.7 points at pass@1 and 0.5--1.7 points at pass@32, where no interval lies clearly above zero. Leaving out eight problems that overlap with the training data does not change these conclusions. For SFT on NuminaMath, the largest gain is in number theory, where pass@32 rises from 57.5\% to 71.7\% (Appendix Table~\ref{tab:olympiad-sub}). These subject groups are small, so we treat this as a description, not a test.

\paragraph{GSM8K.} The four \chatp{} RL runs trained on MATH gain 2.0--2.6 points here under \plainp{}. Much of this is formatting. The base model leaves 6.2\% of its answers without a readable box, against 3.2--4.5\% for the RL models. When a second grader also accepts unboxed answers, the gains shrink to 0--0.7 points (Appendix~\ref{app:prompts}).

\begin{figure*}[t]
\centering
\includegraphics[width=\textwidth]{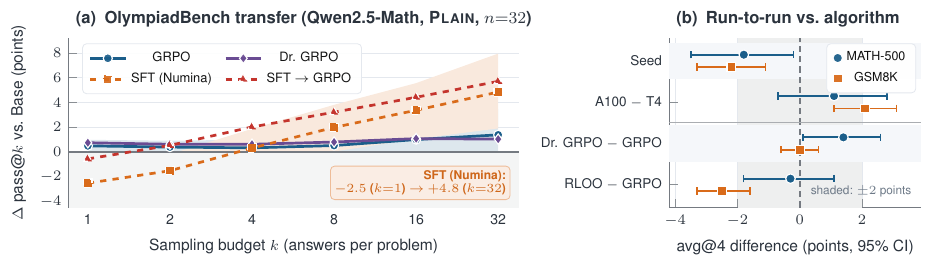}
\caption{(a)~Change in pass@$k$ on OlympiadBench (Qwen2.5-Math-1.5B, \plainp{}; bands are 95\% intervals for GRPO and SFT). SFT on NuminaMath starts below the base model and ends above it. (b)~Differences from changing the seed or GPU type compared with differences between RL algorithms (values and prompts in Table~\ref{tab:noise}, 95\% intervals).}
\label{fig:olympiad}
\end{figure*}

\subsection{How Much Do Results Vary Between Runs?}
\label{sec:noise}

Most RL gains above are 1--3 points, so we need to know how far scores move when nothing important changes. Repeating a test on the same model is not the problem: three repeats agree within 0.2 points (Appendix~\ref{app:variation}). Repeating the training matters more (Table~\ref{tab:noise}, Figure~\ref{fig:olympiad}b). A second GRPO seed lowers MATH-500 accuracy by 1.8 points and GSM8K accuracy by 2.2 points under \chatp{}; this comparison also uses a different sampling seed for the test. Running the same code, data, and seed on A100 instead of T4 GPUs raises them by 1.1 and 2.1 points.

\begin{table}[t]
\centering
\small
\setlength{\tabcolsep}{1.6pt}
\begin{tabular}{@{}p{0.36\columnwidth}ll@{}}
\toprule
Contrast (prompt) & MATH-500 & GSM8K \\
\midrule
GRPO seed 1 $-$ seed 0 (\chatp) & $-1.8$\ci{-3.5}{-0.2} & $-2.2$\ci{-3.3}{-1.1} \\
A100 $-$ T4, Numina (\chatp) & $+1.1$\ci{-0.7}{+2.8} & $+2.1$\ci{+1.1}{+3.1} \\
Dr.~GRPO $-$ GRPO (\plainp) & $+1.4$\ci{+0.1}{+2.6} & $+0.0$\ci{-0.6}{+0.6} \\
RLOO $-$ GRPO (\chatp) & $-0.3$\ci{-1.8}{+1.1} & $-2.5$\ci{-3.3}{-1.6} \\
\bottomrule
\end{tabular}
\caption{Changing only the seed or the GPU type moves scores about as much as changing the RL algorithm (Qwen2.5-Math-1.5B, accuracy over 4 answers, points, paired 95\% intervals). The test prompt is in parentheses. Each row compares one pair of runs.}
\label{tab:noise}
\end{table}

With 64 answers under \plainp{}, the two GRPO seeds differ by 0.7 points at pass@1\ci{+0.4}{+1.1}. Dr.~GRPO exceeds GRPO by 0.6 points\ci{+0.3}{+0.9}, and GRPO exceeds RLOO by 0.5\ci{+0.3}{+0.8}. These intervals exclude zero, yet each difference from GRPO is smaller than the difference between two GRPO seeds. The largest gap, between Dr.~GRPO and RLOO, is 1.2 points. With one or two seeds per algorithm, we do not rank them. Each comparison here uses a single pair of runs, which shows that such shifts occur but not how often. The coverage result does not depend on such small differences: all seven RL runs on Qwen2.5-Math agree.

\paragraph{Light regularization.} The model's uncertainty about its next word, measured as entropy, falls from about 0.9 to 0.3 during GRPO, which could in principle reduce coverage. Adding a small entropy bonus or a penalty for moving away from the base model leaves the final entropy similar and pass@64 within 0.4 points of the base model (Appendix~\ref{app:entropy}). These settings were probably too weak to test the idea properly.

\section{Related Work}
\label{sec:related}

\paragraph{Does RL add new abilities?} \citet{yue2025does} found that RL-trained models beat their base models at small $k$ but match or trail them at large $k$. The study closest to ours is by \citet{yang2026kernel}, who also trains GRPO and SFT from Qwen2.5-Math-1.5B. With up to 4,096 answers per problem, all four GRPO models fall behind the base model beyond about 200 answers, while SFT stays ahead. Other work diagnoses cases where coverage shrinks~\citep{zhou2026boundary}, or approximates the pass@$k$ curves of RL models by budgeted search over base-model answers~\citep{sun2026base}. \citet{shao2025spurious} showed that Qwen2.5-Math improves even with random or format-only rewards. We use fewer tries, but we vary the SFT solutions, test a second base model, and compare the training and test prompts.

\paragraph{Prompts and evaluation.} \citet{liu2025understanding} showed that the chat template lowers the accuracy of the Qwen2.5-Math base model, and \citet{wu2025reasoning} reported similar template effects for Qwen2.5. \citet{chilaka2026passk} showed that pass@$k$ conclusions depend on the prompt, the decoding settings, and the sample size. These findings are the reason for our shared prompt.

\paragraph{SFT, RL, and algorithms.} \citet{chu2025sft} argued that SFT memorizes while RL generalizes. In our setting, the ranking of the two depends on the solutions used for SFT. GRPO~\citep{shao2024deepseekmath} builds on proximal policy optimization~\citep{schulman2017ppo} but replaces its learned value model with rewards normalized within a group of answers. Dr.~GRPO~\citep{liu2025understanding} removes part of that normalization, and RLOO~\citep{ahmadian2024back} compares each answer with the average of the others. We did not run DAPO~\citep{yu2025dapo}, which changes the clipping rule and the sampling of prompts as well as the loss and would not fit our one-change-at-a-time comparison. \citet{cui2025entropy} linked falling entropy to stalled progress in RL.

\section{Discussion}
\label{sec:discussion}

\paragraph{What the results mean.} In our setting, a short RL run mostly turns occasional successes into more frequent ones. On Qwen2.5-Math-1.5B we detect no net change in coverage within 64 tries; on Qwen3-1.7B-Base we find a small one with GRPO. SFT can widen that reach when it provides solutions of a suitable kind, and it can also do serious harm. Combining the two worked best on MATH-500: SFT on NuminaMath raised coverage, and RL then raised reliability without a detected loss of coverage.

\paragraph{Recommendations.} Three habits would make RL results easier to interpret. First, test the base and trained models with the same neutral prompt as well as the training prompt. Second, report pass@$k$ at a large $k$ before claiming that a model has gained new abilities. Third, repeat training with other seeds before ranking methods that differ by 1--2 points.

\paragraph{Limitations.} We study two small models from one family, with LoRA adapters and 70 RL steps. Larger models, full fine-tuning, or longer training may behave differently. We tried to add Llama-3.2-3B, but it solved too few problems to be trained with our reward (Appendix~\ref{app:screen}). Most settings have one training seed, including the \plainp{}-trained control on Qwen2.5-Math. Except for the two \plainp{}-trained runs, RL models were trained with \chatp{} and tested with \plainp{}, which may not show their full reliability gain. Coverage is measured with at most 64 tries; \citet{yang2026kernel} finds that GRPO falls behind the base model with several hundred, a range we cannot see. \citet{wu2025reasoning} report evidence that Qwen2.5 models saw parts of MATH-500 before release, which may inflate absolute scores; OlympiadBench reduces this concern but does not remove it. Some Qwen2.5-Math and Qwen3 results are shared with our companion paper on prompt effects, \emph{Derail, Then Repair}.

\section{Conclusion}
\label{sec:conclusion}

A higher score on one sampled answer does not show that a model can solve new problems. With a fair test prompt, short RL runs made Qwen2.5-Math-1.5B more reliable on problems it could already solve sometimes, and we detected no gain in coverage. SFT on long NuminaMath solutions raised coverage on this model, while SFT on short MATH solutions lowered reliability without a detected change in coverage. Qwen3-1.7B-Base showed a small coverage gain from GRPO, so the outcome depends on the starting model. Reporting coverage, a shared prompt, and repeated runs makes these differences visible.

\section*{Ethical Statement}

This work investigates how post-training methods for language models are evaluated. It uses public models and public mathematics benchmarks, involves no human subjects or personal data, and trains only small LoRA adapters on academic-scale GPUs. Its main effect should be on how training gains are reported. Generative AI tools assisted with design feedback, analysis code, and editing; the authors checked all material and take full responsibility for every result and claim.

\label{sec:body-end}
\bibliography{refs}

\appendix
\raggedbottom

\section*{Technical Appendix}
\label{app:pdf-start}
\noindent\textbf{When RLVR Sharpens and SFT Expands: Reliability, Coverage, and Boundaries in Small Math Models}

\section{Overview of the Appendix}
\label{app:overview}

This appendix gives the material that a reader needs to check or repeat each result of the main paper. It follows the order of the paper's argument. Appendix~\ref{app:setup} specifies the models, data, algorithms, and compute. Appendix~\ref{app:prompts} gives the exact prompts and the full evidence for the prompt control of Section~\ref{sec:prompt}. Appendix~\ref{app:dynamics} shows how training unfolds. Appendices~\ref{app:passk} and~\ref{app:perproblem} give the complete pass@$k$ and per-problem results behind Sections~\ref{sec:passk}--\ref{sec:qwen3}. Appendix~\ref{app:sftdata} details the SFT-data comparison of Section~\ref{sec:sft}, Appendix~\ref{app:variation} the run-to-run variation of Section~\ref{sec:noise}, and Appendix~\ref{app:entropy} the regularization runs. Appendix~\ref{app:screen} reports the screen for a non-Qwen model family, Appendix~\ref{app:failed} lists the checks on the training code, and Appendix~\ref{app:stats} defines every statistical procedure. Table~\ref{tab:claimmap} maps each main claim to its evidence.

\begin{table}[ht]
\centering
\small
\setlength{\tabcolsep}{3pt}
\begin{tabular}{@{}p{0.52\columnwidth}p{0.40\columnwidth}@{}}
\toprule
Claim in the main paper & Evidence \\
\midrule
The chat template damages the base model & Tables~\ref{tab:prompt-full}--\ref{tab:levels-chat} \\
Qwen2.5-Math RL has similar pass@64 & Tables~\ref{tab:passk-q25}, \ref{tab:countbins}; Figure~\ref{fig:scatter} \\
The gain follows the base model's success rate & Tables~\ref{tab:splithalf}, \ref{tab:bins-plain} \\
SFT on NuminaMath improves coverage & Tables~\ref{tab:passk-numina}, \ref{tab:olympiad-abs} \\
Qwen3 behaves differently & Tables~\ref{tab:passk-q3}, \ref{tab:olympiad-abs} \\
The SFT data changes the ranking of SFT and RL & Tables~\ref{tab:recipes}, \ref{tab:reversal} \\
Seed, hardware, and algorithm effects are similar in size & Tables~\ref{tab:noise}, \ref{tab:repro}; Figure~\ref{fig:hardware} \\
Weak regularization has small effects & Table~\ref{tab:reg}; Figure~\ref{fig:entropy} \\
\bottomrule
\end{tabular}
\caption{Where the evidence for each main claim appears in this appendix.}
\label{tab:claimmap}
\end{table}

\section{Experimental Setup in Full}
\label{app:setup}

Every run in the paper shares one configuration, and each method changes only the settings named in this section. We first list the shared settings, then describe the training data, the three RL algorithms, SFT, the reward, the second base model, and the compute each run needs.

\subsection{Shared Configuration}

Table~\ref{tab:config} lists the settings shared by every run. Two choices deserve a comment. First, the T4 GPU has no support for bfloat16, so all computation uses 16-bit floating point with loss scaling, while the LoRA weights and optimizer state stay in 32-bit floating point. Second, each optimizer step uses all 128 answers of the step once (one on-policy update), with a clipped policy objective and group-based advantages.

\begin{table*}[tb]
\centering
\small
\setlength{\tabcolsep}{3pt}
\begin{tabular}{@{}p{0.18\textwidth}p{0.78\textwidth}@{}}
\toprule
Setting & Value \\
\midrule
Base models & Qwen2.5-Math-1.5B (main); Qwen3-1.7B-Base (second) \\
Adapter & LoRA, rank 32, $\alpha=64$, all linear layers inside transformer blocks excluding output head (36.9M trainable parameters for Qwen2.5-Math) \\
Precision \& memory & fp16 computation with gradient scaling; fp32 LoRA weights and AdamW state; FSDP with gradient checkpointing (parameter, optimizer, and activation offloading disabled); PyTorch scaled dot-product attention for training and Triton attention for vLLM rollouts \\
Hardware \& software & 2$\times$ NVIDIA T4 (16 GB), plus one repeat on 2$\times$ A100; verl 0.7.1, vLLM 0.11.2, PyTorch 2.9.0, Transformers 4.57.6, PEFT 0.20.0 \\
SFT & 2 epochs, global batch 32 (micro-batch 2/GPU $\times$ 8 accumulation steps), max length 1,024, AdamW ($\beta=(0.9,0.999)$, $\epsilon=10^{-8}$, weight decay 0, gradient clip 1.0), lr $10^{-4}$, 10-step linear warm-up, cosine decay to 10\% \\
RL batch \& optimizer & 16 prompts $\times$ 8 answers per step (128 total), 70 steps; PPO mini-batch 16, per-GPU micro-batch 1, 1 on-policy epoch, mini-batch shuffling disabled; AdamW ($\beta=(0.9,0.999)$, $\epsilon=10^{-8}$, weight decay 0), lr $10^{-5}$, 3-step (5\%) linear warm-up then constant, gradient clip 1.0 \\
RL rollouts & vLLM (tensor parallelism 1, 45\% GPU memory, CUDA graphs and prefix caching enabled, max 4,096 batched tokens and 256 concurrent sequences); temperature 1.0, top-$p$ 1.0, top-$k$ disabled ($-1$), repetition penalty 1.0; max 512 prompt and 1,536 response tokens; stop at EOS \texttt{<|endoftext|>} (ID 151643) \\
Loss \& reward & Clipped surrogate (clip ratio 0.2), token-mean for GRPO/RLOO, fixed-width 1,536 for Dr.~GRPO; KL and entropy terms disabled (except Appendix~\ref{app:entropy}); binary reward 1 if the last \verb|\boxed{}| answer is mathematically equivalent to the reference under Math-Verify, else 0 \\
Evaluation & Temperature 0.6, top-$p$ 0.95, at most 2,048 new tokens, sampling seed 0 by default (per-problem seed = base seed + index); 4 answers (avg@4), 64 on MATH-500 (pass@$k$), 32 on OlympiadBench \\
\bottomrule
\end{tabular}
\caption{Complete shared configuration across hardware, optimization, rollout sampling, loss, and evaluation.}
\label{tab:config}
\end{table*}

\subsection{Training Data}
\label{app:data}

The first training set contains all 5,528 training problems of MATH at difficulty levels 3--5. Its human-written solutions serve as SFT targets; 127 solutions longer than 1,024 tokens are dropped, leaving 5,401. The second training set draws from four NuminaMath-CoT subsets: Chinese K-12, Olympiads, AoPS Forum, and AMC/AIME. We exclude the parts derived from MATH or GSM8K and the synthetic rewrites of those sets, because they risk leaking test problems.

Problems are taken in a fixed hash order from a pool of 60,000 candidates, and the first 5,528 that pass every filter are kept, so that both training sets have the same size and each RL step costs the same. Table~\ref{tab:numina-filter} lists why candidates were rejected, and Table~\ref{tab:datashape} compares the two sets. Every reference answer in both sets is graded correct by our reward function, so no training problem is unlearnable because of a grading error.

\begin{table}[ht]
\centering
\small
\begin{tabular}{@{}p{0.72\columnwidth}r@{}}
\toprule
Reason for rejection & Candidates \\
\midrule
Multiple-choice problem & 6,183 \\
Proof problem & 3,385 \\
Answer hard to grade (words, equations, inequalities) & 1,940 \\
Several answers & 1,799 \\
Answer longer than 32 characters & 1,433 \\
Solution longer than the SFT limit & 795 \\
Problem refers to a figure & 469 \\
Duplicate & 347 \\
No \verb|\boxed{}| in the solution & 109 \\
Prompt longer than 512 tokens & 14 \\
13-word overlap with MATH-500 or GSM8K & 7 \\
Malformed \verb|\boxed{}| & 1 \\
\midrule
Examined in total / kept & 22,010 / 5,528 \\
\bottomrule
\end{tabular}
\caption{Construction of the NuminaMath training set. Kept problems come from the Chinese K-12 (3,716), Olympiads (1,465), AoPS Forum (307), and AMC/AIME (40) subsets.}
\label{tab:numina-filter}
\end{table}

\subsection{RL Algorithms}
\label{app:algorithms}

\begin{figure}[ht]
\centering
\includegraphics[width=\columnwidth]{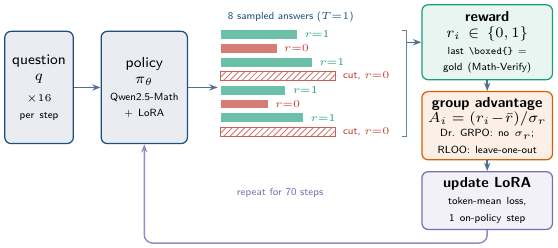}
\caption{One RL step. For each of 16 problems the policy samples 8 answers. An answer earns reward 1 only if its last \texttt{\textbackslash boxed\{\}} matches the reference. Advantages are computed within each group of eight. Dr.~GRPO also uses a fixed response-width divisor in the loss.}
\label{fig:grpo}
\end{figure}

The three RL algorithms differ only in how they turn the 8 rewards of one prompt into advantages and how they average the loss over tokens. Figure~\ref{fig:grpo} sketches one step. Let $r_1,\dots,r_G$ be the binary rewards of the $G=8$ answers to one prompt, with mean $\bar r$ and standard deviation $s_r$. The advantage of answer $i$, shared by all its tokens, is
\begin{align}
\text{GRPO:}\quad & A_i=(r_i-\bar r)/(s_r+\epsilon),\\
\text{Dr.~GRPO:}\quad & A_i=r_i-\bar r,\\
\text{RLOO:}\quad & A_i=r_i-\tfrac{1}{G-1}\textstyle\sum_{j\ne i}r_j=\tfrac{G}{G-1}(r_i-\bar r).
\end{align}
GRPO and RLOO average the loss over all response tokens in the batch. Dr.~GRPO sums the loss within each answer and divides by the fixed response limit of 1,536 tokens, which removes the bias of per-answer length normalization~\citep{liu2025understanding}. Within one group, the RLOO advantage equals the Dr.~GRPO advantage times the constant $G/(G-1)$, and it equals the GRPO advantage times $(s_r+\epsilon)G/(G-1)$. The loss aggregation also changes the batch scaling for Dr.~GRPO. A prompt whose 8 answers all receive the same reward contributes no gradient under any of the three algorithms.

\subsection{Supervised Fine-Tuning}

SFT uses the same LoRA adapter as RL and trains it on the reference solutions with a token-mean cross-entropy loss over solution tokens only; prompt tokens are masked. Each target ends with the end-of-sequence token, so SFT also teaches the model to stop. Training runs for two epochs with a global batch of 32 sequences: 336 optimizer steps on MATH and 344 on NuminaMath. The learning rate warms up linearly and then decays with a cosine schedule to 10\% of its peak. The final adapter is evaluated without checkpoint selection. SFT$\to$GRPO loads this adapter and continues with the full GRPO recipe under the same chat prompt.

\subsection{Reward and Grading}

The reward function extracts the last \verb|\boxed{}| or \verb|\fbox{}| expression of an answer, balancing nested braces. It first compares a normalized string form with the reference and otherwise asks Math-Verify whether the two expressions are mathematically equivalent. A missing, empty, or unbalanced box receives reward 0, and there is no separate format reward. Training and evaluation use the exact same answer extractor and equivalence checker, so evaluation measures precisely what training optimizes. We checked graded answers by hand and found errors that change any model's score by at most 0.1 point in the MATH-500 comparison we checked. An answer is counted as truncated if it reaches the token limit. A correct answer extracted before the limit can still receive credit.

\subsection{Second Base Model}

Qwen3-1.7B-Base was chosen by a screen on MATH-500 under \plainp. It scored 58.7\% with four answers per problem, and 93.8\% of its answers contained a readable box, which made it suitable for RL with a correctness reward. On Qwen3 we trained GRPO, Dr.~GRPO, and RLOO with seed 0 under \chatp, a separate GRPO run under \plainp, and SFT on each training set, all with the recipe of Table~\ref{tab:config}. Qwen3's chat penalty under our evaluation protocol is 4.0 points, much smaller than Qwen2.5-Math's 26.8 points.

\subsection{Compute}
\label{app:compute}

Table~\ref{tab:compute} lists the wall-clock cost of each kind of run. One RL step takes about 7 minutes on two T4 GPUs: generation takes 121 seconds, recomputing log-probabilities 69 seconds, and the actor update 214 seconds. The update dominates because each GPU processes one answer at a time; we keep this micro-batch size fixed across the matched runs. On two A100 GPUs, the same run takes 4.3 hours instead of 8.2 hours. Evaluation time tracks answer length: the base model under \chatp{} writes 1,149 tokens per MATH-500 answer on average, and its 64-answer evaluation takes 5 hours and 17 minutes.

\begin{table}[ht]
\centering
\small
\setlength{\tabcolsep}{3pt}
\begin{tabular}{@{}lrr@{}}
\toprule
Run & Training & Per step \\
\midrule
SFT (MATH) & 33 min & 5.9 s \\
SFT (NuminaMath) & 45 min & 7.8 s \\
GRPO, seed 0 & 8 h 19 min & 428 s \\
GRPO, seed 1 & 8 h 24 min & 432 s \\
Dr.~GRPO & 8 h 14 min & 424 s \\
RLOO & 8 h 12 min & 422 s \\
SFT$\to$GRPO (MATH) & 6 h 44 min & 346 s \\
GRPO (NuminaMath), T4 & 8 h 10 min & 420 s \\
GRPO (NuminaMath), A100 & 4 h 20 min & 220 s \\
SFT$\to$GRPO (NuminaMath) & 6 h 56 min & 357 s \\
\bottomrule
\end{tabular}
\caption{Wall-clock training time on two T4 GPUs unless noted. SFT$\to$GRPO runs exclude the preceding SFT stage. They are faster per step because their answers are shorter.}
\label{tab:compute}
\end{table}

\section{Prompts and the Prompt Control}
\label{app:prompts}

The prompt control of Section~\ref{sec:prompt} rests on one observation: the base model behaves very differently under the two prompts, while the models trained with \chatp{} are much less sensitive to the test prompt. This section gives the exact prompts, then the full evidence for that observation, and then three checks of simpler explanations.

\subsection{Exact Prompt Strings}

\begin{figure}[ht]
\centering
\includegraphics[width=\columnwidth]{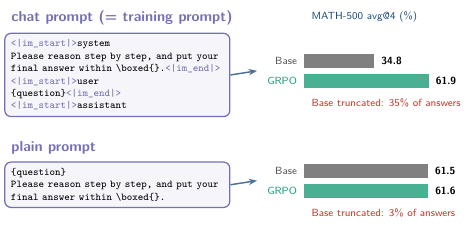}
\caption{The two evaluation prompts and their effect on MATH-500 accuracy. The chat template makes the base model run on past its answer; after GRPO, far fewer answers reach the token limit. Under \plainp, the base model already stops and scores as well as GRPO.}
\label{fig:prompts}
\end{figure}

The \chatp{} prompt renders as follows; \texttt{\{question\}} is replaced by the problem, and a newline follows the final word \texttt{assistant}.
\begin{lstlisting}
<|im_start|>system
Please reason step by step, and put your final answer within \boxed{}.<|im_end|>
<|im_start|>user
{question}<|im_end|>
<|im_start|>assistant
\end{lstlisting}
The \plainp{} prompt contains the problem and the same instruction, without chat markers:
\begin{lstlisting}
{question}
Please reason step by step, and put your final answer within \boxed{}.
\end{lstlisting}
Figure~\ref{fig:prompts} shows the effect of the two prompts on the base model and on GRPO.

\subsection{All Models under Both Prompts}

Table~\ref{tab:prompt-full} extends Table~\ref{tab:prompt} of the main paper to every Qwen2.5-Math model and to GSM8K. Under \chatp, every RL model trained with \chatp{} appears far stronger than the base model on both benchmarks. Under \plainp, the RL models trained from the base model lie within 3.5 points of the base model on both benchmarks, and the SFT-to-GRPO model initialized on NuminaMath has the largest MATH-500 gain in this table.

\begin{table*}[t]
\centering
\small
\setlength{\tabcolsep}{4pt}
\begin{tabular}{@{}lrrlrrl@{}}
\toprule
& \multicolumn{3}{c}{MATH-500} & \multicolumn{3}{c}{GSM8K} \\
\cmidrule(lr){2-4}\cmidrule(lr){5-7}
Model & \chatp & \plainp & \plainp{} $-$ Base \plainp & \chatp & \plainp & \plainp{} $-$ Base \plainp \\
\midrule
Base & 34.8 & 61.5 & reference & 38.2 & 69.4 & reference \\
SFT (MATH) & 44.0 & 45.1 & $-16.4$\ci{-19.3}{-13.6} & 67.1 & 67.3 & $-2.1$\ci{-3.9}{-0.3} \\
SFT$\to$GRPO (MATH) & 47.2 & 48.0 & $-13.5$\ci{-16.4}{-10.8} & 70.1 & 71.1 & $+1.6$\ci{-0.2}{+3.4} \\
GRPO, seed 0 & 61.9 & 61.6 & $+0.1$\ci{-1.4}{+1.6} & 71.5 & 72.0 & $+2.6$\ci{+1.6}{+3.6} \\
GRPO, seed 1 & 60.1 & 61.4 & $-0.1$\ci{-1.7}{+1.4} & 69.2 & 71.4 & $+2.0$\ci{+1.0}{+3.0} \\
Dr.~GRPO & 63.2 & 63.0 & $+1.6$\ci{-0.1}{+3.1} & 72.7 & 72.0 & $+2.6$\ci{+1.6}{+3.6} \\
RLOO & 61.6 & 62.6 & $+1.1$\ci{-0.3}{+2.5} & 69.0 & 71.5 & $+2.0$\ci{+1.1}{+2.9} \\
GRPO (\plainp-trained) & 39.1 & 62.1 & $+0.6$\ci{-1.1}{+2.2} & 44.1 & 72.9 & $+3.5$\ci{+2.4}{+4.5} \\
SFT (NuminaMath) & 66.2 & 63.5 & $+2.0$\ci{-0.6}{+4.8} & 80.0 & 80.4 & $+11.0$\ci{+9.5}{+12.5} \\
GRPO (NuminaMath), T4 & 59.2 & 61.5 & $-0.1$\ci{-1.1}{+1.1} & 65.1 & 70.1 & $+0.6$\ci{+0.1}{+1.2} \\
GRPO (NuminaMath), A100 & 60.2 & 61.7 & $+0.2$\ci{-0.9}{+1.4} & 67.2 & 70.3 & $+0.9$\ci{+0.1}{+1.6} \\
SFT$\to$GRPO (NuminaMath) & 69.2 & 66.0 & $+4.5$\ci{+1.8}{+7.2} & 81.1 & 81.1 & $+11.7$\ci{+10.1}{+13.2} \\
\bottomrule
\end{tabular}
\caption{Selected Qwen2.5-Math-1.5B models under the training (\chatp) prompt and the shared \plainp{} prompt: avg@4 in \%, and the paired difference from the base model under \plainp{} with a 95\% interval over problems. Each row is one training seed except where noted.}
\label{tab:prompt-full}
\end{table*}

The GSM8K differences of the \chatp-trained RL models, between $+0.6$ and $+2.6$ points, are about the size of the seed and hardware spread on that benchmark (2.2 and 2.1 points; Table~\ref{tab:noise}). A second grader that also reads unboxed answers shrinks them further, to between 0 and $+0.7$ points, mostly because the base model leaves more correct answers outside a box under \plainp{} (6.2\% of its answers have no readable box, against 3.2--4.5\% for the MATH-trained RL models). That grader also misses a few correct answers for every model, so we use it only as a sensitivity check.

\subsection{Why the Base Model Fails under the Chat Prompt}

Table~\ref{tab:truncation} shows that the base model's main failure under \chatp{} is a failure to stop. It reaches the 2,048-token limit on 35.5\% of its MATH-500 answers and 36.2\% of its GSM8K answers, and these answers are almost never correct. When the model does stop, 51.9\% of its MATH-500 answers are correct. Reading the truncated answers shows the model solving the problem, then continuing with new problems, repeated instructions, or web-page residue such as sign-up lines. SFT cures this by teaching short solutions (256 tokens on average), while GRPO keeps longer reasoning (670 tokens) that is more often correct when it finishes (64.9\% against SFT's 44.9\%).

\begin{table}[ht]
\centering
\small
\setlength{\tabcolsep}{2.5pt}
\begin{tabular}{@{}lrrrr@{}}
\toprule
Model & Tokens & Truncated & Acc.\ finished & Acc.\ truncated \\
\midrule
Base & 1,149 & 35.5\% & 51.9\% & 3.7\% \\
SFT & 256 & 2.2\% & 44.9\% & 0.0\% \\
SFT$\to$GRPO & 242 & 1.5\% & 47.9\% & 0.0\% \\
GRPO, seed 0 & 670 & 4.8\% & 64.9\% & 2.1\% \\
GRPO, seed 1 & 709 & 6.8\% & 63.9\% & 7.4\% \\
Dr.~GRPO & 634 & 2.9\% & 65.1\% & 0.0\% \\
RLOO & 688 & 5.8\% & 64.9\% & 7.8\% \\
\bottomrule
\end{tabular}
\caption{Answer length and truncation on MATH-500 under \chatp{} (4 answers per problem): mean answer tokens, share of answers that reach the 2,048-token limit, and accuracy among finished and truncated answers.}
\label{tab:truncation}
\end{table}

The failure is easy to see in a single answer. For the MATH-500 problem ``Write $\frac{3}{20}$ as a decimal'' (gold answer 0.15), one of the base model's answers under \chatp{} ends as follows, after it has used up the 2,048-token budget:

\begin{quote}
\small\ttfamily\interlinepenalty=10000
\ldots{} signup / Write \$\textbackslash frac\{3\}\{20\}\$ as a decimal. signup / Write \$\textbackslash frac\{3\}\{20\}\$ as a decimal. signup / Write \$\textbackslash frac\{3\}\{20\}\$ as a decimal. signup / \ldots
\end{quote}

\noindent The output repeats the question, and the grader extracts $\frac{3}{20}$ from a copied fragment. Other capped outputs repeat similar fragments with different filler text.

\subsection{Checks on the Prompt Control}

Three checks test simpler explanations. First, the effect is not specific to our instruction text. With the problem alone and no instruction, the base model scores 58.2\% on MATH-500 and 62.9\% on GSM8K, close to \plainp{} and far above \chatp; with 64 answers, it reaches pass@1 58.0\% and pass@64 93.8\%, and it truncates only 3.0\% of its answers. Second, the effect is not an artifact of sampling. Greedy decoding gives 36.4\% under \chatp{} and 61.4\% without a template, which reproduces the 33.0\% and 61.8\% reported by \citet{liu2025understanding}. Third, the effect is not an artifact of a single evaluation. Two repeated evaluations of the base model and of SFT agree within 0.2 points (Table~\ref{tab:repro}).

\subsection{The Prompt Also Changes the Per-Level Picture}

\begin{figure}[ht]
\centering
\includegraphics[width=\columnwidth]{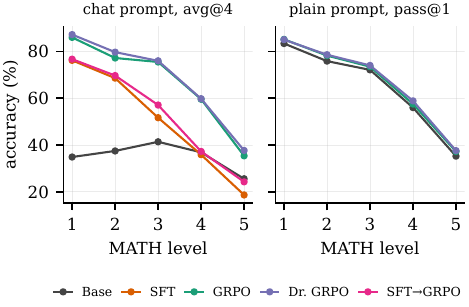}
\caption{MATH-500 accuracy by difficulty level. Left: \chatp, avg@4. Right: \plainp, pass@1 estimated from 64 answers per problem.}
\label{fig:levels}
\end{figure}

Table~\ref{tab:levels-chat} breaks MATH-500 accuracy down by difficulty level under \chatp. Read alone, it suggests that RL helps most on the hardest problems (level~5: 25.6\% to 35.4\%) and that SFT hurts them (18.7\%). Under \plainp, the base model already reaches 36.9\% on level~5 and GRPO 38.6\%, so RL's apparent level-5 gain disappears, while SFT on MATH still hurts level~5 (19.0\%). Figure~\ref{fig:levels} shows the same comparison with 64 answers per problem under \plainp.

\begin{table}[ht]
\centering
\small
\setlength{\tabcolsep}{3.5pt}
\begin{tabular}{@{}lrrrrr@{}}
\toprule
Model & L1 & L2 & L3 & L4 & L5 \\
\midrule
Base & 34.9 & 37.5 & 41.4 & 36.9 & 25.6 \\
SFT & 76.2 & 68.6 & 51.7 & 35.9 & 18.7 \\
SFT$\to$GRPO & 76.7 & 69.7 & 57.1 & 37.3 & 24.3 \\
GRPO, seed 0 & 86.0 & 77.2 & 75.5 & 59.6 & 35.4 \\
GRPO, seed 1 & 79.7 & 78.9 & 72.1 & 57.2 & 34.3 \\
Dr.~GRPO & 87.2 & 79.7 & 76.0 & 59.8 & 37.7 \\
RLOO & 83.7 & 81.1 & 75.0 & 57.4 & 34.9 \\
\bottomrule
\end{tabular}
\caption{MATH-500 avg@4 (\%) by difficulty level under \chatp. Levels 1--5 contain 43, 90, 105, 128, and 134 problems.}
\label{tab:levels-chat}
\end{table}

\section{Training Dynamics}
\label{app:dynamics}

\begin{figure*}[t]
\centering
\includegraphics[width=\textwidth]{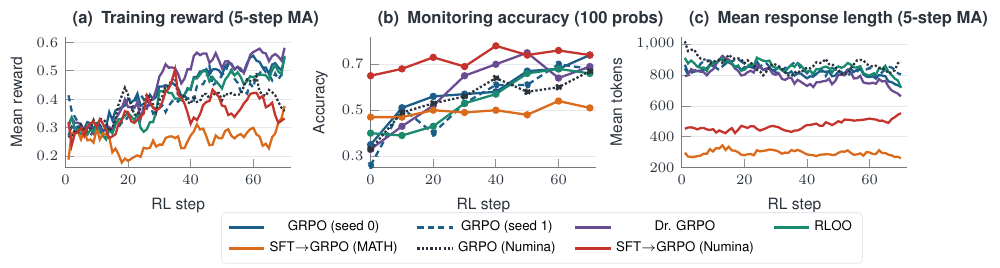}
\caption{RL training curves under \chatp: training reward (5-step moving average), accuracy on a fixed 100-problem MATH-500 monitoring subset (one answer per problem), and mean response length. Runs initialized from the short-solution MATH SFT adapter keep short answers and flat reward; runs initialized from the long-solution NuminaMath SFT adapter start high and keep improving.}
\label{fig:training}
\end{figure*}

The training curves show how RL reaches its final models and how SFT$\to$GRPO differs between the two training sets. Figure~\ref{fig:training} shows every RL run on two T4 GPUs, and Table~\ref{tab:grpo-curve} summarizes GRPO in blocks of 10 steps.

\begin{table}[ht]
\centering
\small
\setlength{\tabcolsep}{3pt}
\begin{tabular}{@{}lrrrr@{}}
\toprule
Steps & Reward & Tokens & Truncated & Entropy \\
\midrule
1--10 & 0.307 & 843 & 22.1\% & 0.91 \\
11--20 & 0.364 & 867 & 21.2\% & 0.59 \\
21--30 & 0.415 & 847 & 21.0\% & 0.47 \\
31--40 & 0.442 & 802 & 17.4\% & 0.43 \\
41--50 & 0.496 & 823 & 18.0\% & 0.30 \\
51--60 & 0.534 & 805 & 16.5\% & 0.28 \\
61--70 & 0.519 & 759 & 13.0\% & 0.27 \\
\bottomrule
\end{tabular}
\caption{GRPO (seed 0, MATH) in 10-step blocks: mean training reward, mean response tokens, share of rollouts cut at 1,536 tokens, and mean token entropy in nats.}
\label{tab:grpo-curve}
\end{table}

Table~\ref{tab:allcurves} compares the first and last 10-step blocks of every RL run on MATH and NuminaMath. Runs from the base model start with long answers, a fifth of which reach the 1,536-token limit, and end with shorter answers and fewer truncations. Runs from an SFT adapter start with short, finished answers and keep that shape.

\begin{table*}[t]
\centering
\small
\setlength{\tabcolsep}{5pt}
\begin{tabular}{@{}lrrr@{}}
\toprule
Run & Reward & Tokens & Truncated \\
\midrule
GRPO, seed 0 & 0.307 $\to$ 0.519 & 843 $\to$ 759 & 22.1\% $\to$ 13.0\% \\
Dr.~GRPO & 0.304 $\to$ 0.558 & 832 $\to$ 713 & 21.7\% $\to$ 9.8\% \\
RLOO & 0.295 $\to$ 0.511 & 867 $\to$ 789 & 23.8\% $\to$ 16.5\% \\
SFT$\to$GRPO (MATH) & 0.278 $\to$ 0.302 & 290 $\to$ 278 & 0.4\% $\to$ 0.4\% \\
GRPO (Numina) & 0.307 $\to$ 0.396 & 909 $\to$ 862 & 23.4\% $\to$ 19.0\% \\
SFT$\to$GRPO (Numina) & 0.301 $\to$ 0.355 & 449 $\to$ 525 & 0.1\% $\to$ 0.5\% \\
\bottomrule
\end{tabular}
\caption{First 10-step block $\to$ last 10-step block of each RL run under \chatp: mean training reward, mean response tokens, and share of rollouts cut at 1,536 tokens. Rewards on NuminaMath problems are not comparable in level with rewards on MATH problems.}
\label{tab:allcurves}
\end{table*}

Tables~\ref{tab:curve-drgrpo}--\ref{tab:curve-sftgrpon} give the full 10-step curves of the other five runs. Dr.~GRPO and RLOO follow GRPO closely in reward and length. The two NuminaMath runs differ from each other in the way the main text describes: GRPO from the base model peaks near step 55 and then drifts down, while SFT$\to$GRPO keeps its short, finished answers and lengthens them slowly.

\begin{table}[ht]
\centering
\small
\setlength{\tabcolsep}{3pt}
\begin{tabular}{@{}lrrrr@{}}
\toprule
Steps & Reward & Tokens & Truncated & Entropy \\
\midrule
1--10 & 0.304 & 832 & 21.7\% & 0.33 \\
11--20 & 0.334 & 852 & 20.9\% & 0.29 \\
21--30 & 0.426 & 827 & 20.7\% & 0.23 \\
31--40 & 0.507 & 756 & 14.3\% & 0.17 \\
41--50 & 0.535 & 782 & 13.0\% & 0.14 \\
51--60 & 0.540 & 763 & 13.3\% & 0.13 \\
61--70 & 0.558 & 713 & 9.8\% & 0.11 \\
\bottomrule
\end{tabular}
\caption{Dr.~GRPO (MATH) in 10-step blocks, with the same columns as Table~\ref{tab:grpo-curve}. Reported training entropy uses the Dr.~GRPO fixed-width aggregation and is not directly comparable with the other runs.}
\label{tab:curve-drgrpo}
\end{table}

\begin{table}[ht]
\centering
\small
\setlength{\tabcolsep}{3pt}
\begin{tabular}{@{}lrrrr@{}}
\toprule
Steps & Reward & Tokens & Truncated & Entropy \\
\midrule
1--10 & 0.295 & 867 & 23.8\% & 0.78 \\
11--20 & 0.316 & 863 & 22.5\% & 0.74 \\
21--30 & 0.357 & 876 & 23.4\% & 0.59 \\
31--40 & 0.420 & 845 & 20.2\% & 0.49 \\
41--50 & 0.467 & 853 & 17.5\% & 0.37 \\
51--60 & 0.487 & 824 & 18.5\% & 0.32 \\
61--70 & 0.511 & 789 & 16.5\% & 0.29 \\
\bottomrule
\end{tabular}
\caption{RLOO (MATH) in 10-step blocks, with the same columns as Table~\ref{tab:grpo-curve}.}
\label{tab:curve-rloo}
\end{table}

\begin{table}[ht]
\centering
\small
\setlength{\tabcolsep}{3pt}
\begin{tabular}{@{}lrrrr@{}}
\toprule
Steps & Reward & Tokens & Truncated & Entropy \\
\midrule
1--10 & 0.278 & 290 & 0.4\% & 0.71 \\
11--20 & 0.199 & 309 & 0.6\% & 0.67 \\
21--30 & 0.235 & 308 & 0.6\% & 0.64 \\
31--40 & 0.269 & 300 & 0.7\% & 0.62 \\
41--50 & 0.266 & 291 & 0.5\% & 0.58 \\
51--60 & 0.287 & 291 & 0.7\% & 0.53 \\
61--70 & 0.302 & 278 & 0.4\% & 0.53 \\
\bottomrule
\end{tabular}
\caption{SFT$\to$GRPO (MATH) in 10-step blocks, with the same columns as Table~\ref{tab:grpo-curve}.}
\label{tab:curve-sftgrpo}
\end{table}

\begin{table}[ht]
\centering
\small
\setlength{\tabcolsep}{3pt}
\begin{tabular}{@{}lrrrr@{}}
\toprule
Steps & Reward & Tokens & Truncated & Entropy \\
\midrule
1--10 & 0.307 & 909 & 23.4\% & 0.57 \\
11--20 & 0.359 & 905 & 24.1\% & 0.40 \\
21--30 & 0.384 & 847 & 19.0\% & 0.33 \\
31--40 & 0.429 & 821 & 18.6\% & 0.30 \\
41--50 & 0.408 & 860 & 19.8\% & 0.30 \\
51--60 & 0.441 & 867 & 21.5\% & 0.27 \\
61--70 & 0.396 & 862 & 19.0\% & 0.28 \\
\bottomrule
\end{tabular}
\caption{GRPO (NuminaMath) in 10-step blocks, with the same columns as Table~\ref{tab:grpo-curve}.}
\label{tab:curve-grpon}
\end{table}

\begin{table}[ht]
\centering
\small
\setlength{\tabcolsep}{3pt}
\begin{tabular}{@{}lrrrr@{}}
\toprule
Steps & Reward & Tokens & Truncated & Entropy \\
\midrule
1--10 & 0.301 & 449 & 0.1\% & 0.65 \\
11--20 & 0.312 & 454 & 0.2\% & 0.57 \\
21--30 & 0.359 & 454 & 0.2\% & 0.52 \\
31--40 & 0.409 & 454 & 0.0\% & 0.53 \\
41--50 & 0.384 & 487 & 0.5\% & 0.52 \\
51--60 & 0.388 & 512 & 0.2\% & 0.53 \\
61--70 & 0.355 & 525 & 0.5\% & 0.45 \\
\bottomrule
\end{tabular}
\caption{SFT$\to$GRPO (NuminaMath) in 10-step blocks, with the same columns as Table~\ref{tab:grpo-curve}.}
\label{tab:curve-sftgrpon}
\end{table}

Much of the early training signal is about format and stopping. On the 100-problem monitoring subset, the share of answers that contain a box rises from 67\% before training to 95\% by step 50, and the truncation rate of rollouts falls from 22\% to 13\%. Monitoring accuracy rises from 0.35 to 0.74 over the same steps. This subset is part of MATH-500 and is used only for monitoring, never for checkpoint selection; every reported number uses the full benchmarks.

The two SFT$\to$GRPO runs start from very different policies. From the MATH SFT adapter, the training reward stays between 0.20 and 0.30 for all 70 steps and answers stay near 290 tokens; on the training problems, this policy starts below the base policy (0.28 against 0.31), so RL has little signal to amplify. From the NuminaMath SFT adapter, the reward rises from 0.30 to 0.41 by steps 31--40, ends at 0.36, and answers lengthen from 449 to 525 tokens. A second RL seed from the same NuminaMath adapter agrees on answer length (534 tokens), truncation (0.6\%), and accuracy (70.5\% against 69.2\% on MATH-500 under \chatp, a difference of $+1.2$\ci{-0.2}{+2.6}).

\section{Complete Pass@$k$ Results}
\label{app:passk}

Table~\ref{tab:passk} of the main paper reports differences from the base model at four values of $k$. This section gives the absolute values at every $k$, the corresponding results under \chatp, the breakdown by difficulty level, and the results on OlympiadBench. All tables use the unbiased estimator of Equation~\ref{eq:passk} with 95\% bootstrap intervals over problems.

\subsection{Qwen2.5-Math-1.5B under the Shared Prompt}

Table~\ref{tab:passk-q25} gives absolute pass@$k$ for the base model and selected training runs under \plainp. The curves of the RL models trained from the base model are close to the base curve from $k=8$ on, and these models reach between 92.8\% and 93.8\% at $k=64$. SFT$\to$GRPO on MATH stays below the base model at every $k$, by 11.5 points at pass@1 and by 1.6 points at pass@64.

\begin{table*}[tb]
\centering
\small
\setlength{\tabcolsep}{2pt}
\begin{tabular}{@{}lrrrrrrr@{}}
\toprule
Model & $k=1$ & $k=2$ & $k=4$ & $k=8$ & $k=16$ & $k=32$ & $k=64$ \\
\midrule
Base & 59.8\ci{56.5}{62.8} & 71.4\ci{68.1}{74.4} & 79.7\ci{76.9}{82.6} & 85.4\ci{82.8}{87.9} & 89.1\ci{86.7}{91.6} & 91.5\ci{89.2}{93.6} & 93.2\ci{90.8}{95.2} \\
GRPO & 61.6\ci{58.6}{64.7} & 72.8\ci{69.6}{75.7} & 80.6\ci{77.5}{83.2} & 85.8\ci{83.2}{88.3} & 89.2\ci{86.8}{91.6} & 91.5\ci{89.2}{93.7} & 93.2\ci{90.8}{95.4} \\
Dr.~GRPO & 62.2\ci{59.0}{65.4} & 73.1\ci{70.2}{76.1} & 80.7\ci{77.8}{83.3} & 85.9\ci{83.4}{88.4} & 89.5\ci{87.1}{91.7} & 92.1\ci{89.9}{94.2} & 93.8\ci{91.4}{95.8} \\
RLOO & 61.0\ci{57.9}{64.2} & 72.3\ci{69.2}{75.4} & 80.2\ci{77.3}{83.0} & 85.6\ci{82.9}{88.2} & 89.3\ci{86.7}{91.6} & 91.7\ci{89.3}{93.8} & 93.2\ci{91.0}{95.2} \\
GRPO + KL & 60.8\ci{57.8}{64.0} & 72.2\ci{68.9}{75.2} & 80.2\ci{77.3}{83.0} & 85.6\ci{83.0}{88.2} & 89.3\ci{86.7}{91.5} & 91.6\ci{89.2}{93.8} & 92.8\ci{90.6}{95.0} \\
GRPO, \plainp-tr. & 62.8\ci{59.7}{66.0} & 73.7\ci{70.6}{76.8} & 81.1\ci{78.2}{84.0} & 86.1\ci{83.5}{88.7} & 89.6\ci{87.3}{92.0} & 92.0\ci{89.8}{94.2} & 93.6\ci{91.4}{95.6} \\
SFT$\to$GRPO & 48.3\ci{45.2}{51.6} & 60.2\ci{56.8}{63.6} & 70.0\ci{66.7}{73.2} & 77.8\ci{74.8}{80.7} & 84.2\ci{81.5}{86.8} & 88.9\ci{86.3}{91.2} & 91.6\ci{89.4}{93.8} \\
SFT & 44.9\ci{41.9}{47.8} & 57.7\ci{54.5}{61.1} & 68.1\ci{64.9}{71.2} & 76.5\ci{73.5}{79.4} & 83.3\ci{80.5}{85.8} & 88.7\ci{86.2}{91.0} & 92.6\ci{90.4}{94.6} \\
\bottomrule
\end{tabular}
\caption{MATH-500 pass@$k$ (\%) of Qwen2.5-Math-1.5B models trained on MATH, under \plainp{} with 64 answers per problem. ``\plainp-tr.'' marks the run trained with \plainp{}. A second GRPO seed reaches 60.8\% at pass@1 and 93.2\% at pass@64.}
\label{tab:passk-q25}
\end{table*}

SFT on MATH's short solutions also deserves a note. Under \chatp, it is the only method that narrows coverage: it lies 9.0 points above the base model at pass@1 but 3.2 points below it at pass@64 ($-3.2$\ci{-6.0}{-0.8}). Under \plainp, this narrowing is no longer resolved: SFT lies 14.9 points below the base model at pass@1 and 0.6 points below at pass@64 ($-0.6$\ci{-2.8}{+1.6}). Problem by problem, however, SFT newly solves 13 problems and loses 16, including problems that the base model solves 16--28 times in 64. MATH SFT therefore costs reliability much more than coverage, and its losses are concentrated on problems that the base model handles well.

\subsection{The Same Models under the Training Prompt}

\begin{figure}[ht]
\centering
\includegraphics[width=\columnwidth]{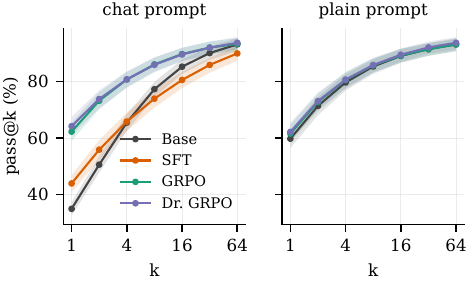}
\caption{MATH-500 pass@$k$ with 95\% bootstrap bands. Left: \chatp, under which the base model truncates 35\% of its answers. Right: \plainp{} for all models.}
\label{fig:passk-chat}
\end{figure}

Table~\ref{tab:passk-chat} and Figure~\ref{fig:passk-chat} show pass@$k$ under \chatp. The RL models lead by 27--29 points at pass@1, by 15 points at $k=4$, and by only $+0.2$\ci{-1.6}{+2.0} (GRPO) at $k=64$. Read alone, this is the sharpening pattern of \citet{yue2025does}. The comparison under \plainp{} shows that most of the small-$k$ gap is the prompt: the base model's pass@1 rises from 34.9\% to 59.8\% when only the prompt changes.

\begin{table}[ht]
\centering
\small
\setlength{\tabcolsep}{3pt}
\begin{tabular}{@{}lrrrrrr@{}}
\toprule
Model & $k=1$ & 4 & 16 & 32 & 64 & maj@64 \\
\midrule
Base & 34.9 & 65.5 & 85.3 & 90.1 & 93.2 & 77.8 \\
SFT & 43.9 & 65.9 & 80.6 & 85.9 & 90.0 & 64.4 \\
GRPO & 62.3 & 80.8 & 89.8 & 92.1 & 93.4 & 78.4 \\
Dr.~GRPO & 64.2 & 80.8 & 89.6 & 92.0 & 93.8 & 77.8 \\
\midrule
Base, no template & 58.0 & 79.5 & 89.3 & 91.9 & 93.8 & 79.0 \\
\bottomrule
\end{tabular}
\caption{MATH-500 pass@$k$ and maj@64 (\%) under \chatp, with 64 answers per problem. The last row is the base model with the problem alone and no template.}
\label{tab:passk-chat}
\end{table}

\subsection{Breakdown by Difficulty and by Success Count}

Table~\ref{tab:levels-passk} breaks pass@1 and pass@64 down by difficulty level under \plainp. RL adds 0.6--2.9 points of pass@1 at every level, and pass@64 stays within about 2 points of the base model at every level, including level~5. Table~\ref{tab:countbins} counts problems by how many of their 64 answers are correct. RL moves problems from the 16--47 range to the 48--64 range, which raises reliability, while the number of problems with zero correct answers stays at 31--36 for every RL-from-base model.

\begin{table}[ht]
\centering
\small
\setlength{\tabcolsep}{2.5pt}
\begin{tabular}{@{}lrrrrr@{}}
\toprule
Model & L1 & L2 & L3 & L4 & L5 \\
\midrule
Base & 83.4/100 & 75.9/97.8 & 72.1/99.0 & 56.0/93.8 & 35.3/82.8 \\
GRPO & 85.2/100 & 78.2/97.8 & 73.5/99.0 & 57.5/95.3 & 37.3/81.3 \\
Dr.~GRPO & 85.0/100 & 78.6/96.7 & 74.0/99.0 & 58.9/96.1 & 37.6/83.6 \\
RLOO & 84.4/100 & 77.8/97.8 & 73.2/99.0 & 56.9/93.8 & 36.6/82.8 \\
GRPO + KL & 84.6/100 & 77.4/97.8 & 72.7/99.0 & 56.9/93.8 & 36.6/81.3 \\
\bottomrule
\end{tabular}
\caption{MATH-500 pass@1 / pass@64 (\%) by difficulty level under \plainp.}
\label{tab:levels-passk}
\end{table}

\begin{table}[ht]
\centering
\small
\setlength{\tabcolsep}{3.5pt}
\begin{tabular}{@{}lrrrrrr@{}}
\toprule
Model & 0 & 1--3 & 4--15 & 16--47 & 48--63 & 64 \\
\midrule
Base & 34 & 25 & 63 & 147 & 168 & 63 \\
GRPO & 34 & 23 & 57 & 135 & 184 & 67 \\
Dr.~GRPO & 31 & 26 & 56 & 136 & 178 & 73 \\
RLOO & 34 & 23 & 58 & 143 & 166 & 76 \\
GRPO + KL & 36 & 23 & 57 & 144 & 167 & 73 \\
\bottomrule
\end{tabular}
\caption{Number of MATH-500 problems by the number of correct answers out of 64, under \plainp.}
\label{tab:countbins}
\end{table}

\subsection{External Solutions}

Table~\ref{tab:passk-numina} gives absolute pass@$k$ for the NuminaMath models, the source of the middle block of Table~\ref{tab:passk}. SFT on NuminaMath and both SFT$\to$GRPO seeds stay above the base model at every $k$, while GRPO trained on the same problems from the base model stays on the base model's curve. The SFT model newly solves 15 problems and loses 3; the two SFT$\to$GRPO seeds newly solve 18 and 15 and lose 2 and 3.

\begin{table*}[tb]
\centering
\small
\setlength{\tabcolsep}{1.0pt}
\begin{tabular}{@{}lrrrrrrr@{}}
\toprule
Model & $k=1$ & $k=2$ & $k=4$ & $k=8$ & $k=16$ & $k=32$ & $k=64$ \\
\midrule
Base & 59.8\ci{56.5}{62.8} & 71.4\ci{68.1}{74.4} & 79.7\ci{76.9}{82.6} & 85.4\ci{82.8}{87.9} & 89.1\ci{86.7}{91.6} & 91.5\ci{89.2}{93.6} & 93.2\ci{90.8}{95.2} \\
SFT (Numina) & 64.4\ci{61.3}{67.4} & 74.8\ci{71.7}{77.7} & 82.3\ci{79.4}{84.9} & 87.6\ci{85.2}{90.0} & 91.2\ci{89.1}{93.3} & 93.7\ci{91.6}{95.5} & 95.6\ci{93.6}{97.4} \\
GRPO (Numina) & 60.5\ci{57.3}{63.6} & 72.0\ci{69.1}{75.1} & 80.1\ci{77.3}{82.8} & 85.6\ci{83.0}{88.1} & 89.1\ci{86.6}{91.4} & 91.4\ci{89.1}{93.6} & 93.2\ci{91.0}{95.2} \\
SFT$\to$GRPO (seed 0) & 66.4\ci{63.3}{69.6} & 76.2\ci{73.2}{79.2} & 83.2\ci{80.6}{85.8} & 88.1\ci{85.6}{90.4} & 91.7\ci{89.4}{93.7} & \textbf{94.4}\ci{92.4}{96.1} & \textbf{96.4}\ci{94.8}{98.0} \\
SFT$\to$GRPO (seed 1) & \textbf{67.1}\ci{64.1}{70.2} & \textbf{76.5}\ci{73.6}{79.5} & \textbf{83.4}\ci{80.6}{86.0} & \textbf{88.3}\ci{86.0}{90.5} & \textbf{91.8}\ci{89.5}{93.7} & 94.0\ci{92.0}{95.8} & 95.6\ci{93.8}{97.4} \\
\bottomrule
\end{tabular}
\caption{MATH-500 pass@$k$ (\%) of the NuminaMath-trained models under \plainp, with 64 answers per problem. Seed~0 and seed~1 are two independent RL runs initialized from the same SFT adapter.}
\label{tab:passk-numina}
\end{table*}

\subsection{Second Base Model}

Table~\ref{tab:passk-q3} gives absolute pass@$k$ for Qwen3-1.7B-Base under \plainp. Unlike on Qwen2.5-Math, the RL curves stay above the base curve at every $k$, although the gap narrows from 4.1--4.8 points at pass@1 to 1.0--2.0 points at pass@32. The separate GRPO run trained under \plainp{} reaches 65.0\% at pass@1 and 94.4\% at pass@64, the same coverage as the GRPO run trained under \chatp. Each of the three algorithms newly solves 10--15 problems and loses 4--8, and every newly solved problem has at most 4 correct answers out of 64 for GRPO and at most 7 out of 64 across all three algorithms.

\begin{table*}[tb]
\centering
\small
\setlength{\tabcolsep}{2pt}
\begin{tabular}{@{}lrrrrrrr@{}}
\toprule
Model & $k=1$ & $k=2$ & $k=4$ & $k=8$ & $k=16$ & $k=32$ & $k=64$ \\
\midrule
Base & 60.0\ci{56.6}{63.1} & 70.4\ci{66.9}{73.7} & 77.7\ci{74.5}{80.8} & 83.2\ci{80.4}{85.9} & 87.1\ci{84.5}{89.6} & 89.9\ci{87.6}{92.3} & 92.2\ci{89.8}{94.4} \\
GRPO & 64.2\ci{61.0}{67.4} & 72.5\ci{69.3}{75.7} & 79.0\ci{76.0}{81.9} & 84.3\ci{81.6}{86.9} & 88.6\ci{86.1}{90.9} & 91.9\ci{89.7}{93.9} & 94.4\ci{92.4}{96.4} \\
Dr.~GRPO & 64.8\ci{61.2}{68.1} & 73.2\ci{70.0}{76.4} & 79.6\ci{76.6}{82.4} & 84.7\ci{82.1}{87.4} & 88.8\ci{86.3}{91.0} & 91.7\ci{89.4}{93.8} & 93.6\ci{91.4}{95.6} \\
RLOO & 64.1\ci{60.9}{67.6} & 72.7\ci{69.5}{75.9} & 79.1\ci{76.1}{82.0} & 84.2\ci{81.4}{86.8} & 88.2\ci{85.6}{90.6} & 90.9\ci{88.4}{93.2} & 92.6\ci{90.2}{94.8} \\
GRPO, \plainp-tr. & 65.0\ci{61.6}{68.2} & 73.2\ci{70.0}{76.3} & 79.6\ci{76.6}{82.5} & 84.8\ci{82.1}{87.4} & 89.0\ci{86.6}{91.3} & 92.3\ci{90.0}{94.3} & 94.4\ci{92.2}{96.4} \\
SFT (MATH) & 34.4\ci{31.7}{37.1} & 46.7\ci{43.6}{49.8} & 58.2\ci{55.0}{61.5} & 68.2\ci{65.0}{71.5} & 76.4\ci{73.4}{79.6} & 82.7\ci{79.8}{85.7} & 87.6\ci{84.8}{90.6} \\
SFT (Numina) & 56.6\ci{53.4}{59.7} & 67.7\ci{64.3}{70.8} & 76.0\ci{72.9}{78.9} & 82.8\ci{80.0}{85.3} & 88.1\ci{85.6}{90.4} & 91.9\ci{89.6}{94.1} & 94.4\ci{92.2}{96.4} \\
\bottomrule
\end{tabular}
\caption{MATH-500 pass@$k$ (\%) of Qwen3-1.7B-Base and the models trained from it, under \plainp{} with 64 answers per problem. Models were trained with \chatp{} unless noted, one seed each; ``\plainp-tr.'' marks the run trained with \plainp{}.}
\label{tab:passk-q3}
\end{table*}

Table~\ref{tab:levels-q3} breaks the Qwen3 results down by difficulty. The pass@1 gain of 3--5 points appears at every level. The pass@64 gain is small and sits in the harder levels, where the base model still misses some problems: 1--4 points in levels 2--5 for the run trained under \chatp, and 3--6 points in levels 4--5 for the run trained under \plainp.

\begin{table}[ht]
\centering
\small
\setlength{\tabcolsep}{1.2pt}
\begin{tabular}{@{}lrrrrr@{}}
\toprule
Model & L1 & L2 & L3 & L4 & L5 \\
\midrule
Base & 88.9/100 & 82.2/98.9 & 73.3/98.1 & 56.5/91.4 & 28.8/81.3 \\
GRPO (\chatp) & 93.6/100 & 87.2/100 & 78.0/100 & 60.5/93.8 & 31.9/85.1 \\
GRPO (\plainp) & 93.6/100 & 87.7/98.9 & 78.6/98.1 & 61.2/96.9 & 33.5/84.3 \\
\bottomrule
\end{tabular}
\caption{Qwen3-1.7B-Base: MATH-500 pass@1 / pass@64 (\%) by difficulty level under \plainp. The label in parentheses is the training prompt.}
\label{tab:levels-q3}
\end{table}

\subsection{OlympiadBench}

Table~\ref{tab:olympiad-abs} gives absolute pass@$k$ values for the transfer results in Section~\ref{sec:transfer}. No problem moves from rarely solved by the base model (at most 1 of 32 answers) to usually solved (at least 16 of 32) for any RL model on either base.

\begin{table}[ht]
\centering
\small
\setlength{\tabcolsep}{1.8pt}
\begin{tabular}{@{}llrr@{}}
\toprule
Base model & Model & pass@1 & pass@32 \\
\midrule
Qwen2.5-Math & Base & 30.5 & 62.8 \\
& GRPO & 31.0 & 64.2 \\
& Dr.~GRPO & \textbf{31.2} & 63.8 \\
& RLOO & 30.9 & 63.3 \\
& GRPO + KL & 30.8 & 64.0 \\
& SFT (MATH) & 15.1 & 59.7 \\
& SFT (Numina) & 28.0 & 67.6 \\
& GRPO (Numina) & 30.9 & 64.5 \\
& SFT$\to$GRPO (N), seed 0 & 29.9 & \textbf{68.5} \\
& SFT$\to$GRPO (N), seed 1 & 31.0 & 67.5 \\
\midrule
Qwen3 & Base & 25.3 & 60.4 \\
& GRPO & 28.3 & \textbf{63.1} \\
& Dr.~GRPO & \textbf{28.4} & 63.0 \\
& RLOO & 27.8 & 62.6 \\
& SFT (MATH) & 9.6 & 51.0 \\
& SFT (Numina) & 23.9 & 61.1 \\
\bottomrule
\end{tabular}
\caption{OlympiadBench (578 text-only problems, 32 answers per problem) under \plainp, in \%.}
\label{tab:olympiad-abs}
\end{table}

Table~\ref{tab:olympiad-sub} splits OlympiadBench by subject. On Qwen2.5-Math, GRPO and Dr.~GRPO stay within 1.6 points of the base model in every subject at both pass@1 and pass@32, and GRPO on NuminaMath has its largest difference on geometry pass@32 ($+5.8$). The two models trained on NuminaMath solutions change the profile instead: they lose 2--5 points of pass@1 in algebra and geometry and gain 14 points of pass@32 in number theory, the subject where the external solutions add the most coverage. On Qwen3, GRPO gains 2--4 points of pass@1 in every subject and 7.7 points of pass@32 in combinatorics, which matches the small coverage gain this base model shows on MATH-500. These subject splits have 106--209 problems each and no intervals, so we read them as descriptive.

\begin{table}[htb]
\centering
\small
\setlength{\tabcolsep}{2.2pt}
\begin{tabular}{@{}lrrrr@{}}
\toprule
Model & Alg. & Comb. & Geom. & Num. \\
\midrule
\multicolumn{5}{@{}l}{\textit{Qwen2.5-Math-1.5B}} \\
Base & 43.8/75.1 & 21.2/54.9 & 23.7/55.5 & 24.3/57.5 \\
GRPO & 44.7/76.6 & 21.3/56.2 & 24.7/57.1 & 24.2/58.5 \\
Dr.~GRPO & 44.9/75.6 & 20.9/56.2 & 24.8/57.1 & 25.5/58.5 \\
SFT (Numina) & 38.5/79.4 & 19.9/57.6 & 19.3/55.5 & 27.7/71.7 \\
GRPO (Numina) & 44.1/75.6 & 21.2/56.9 & 25.0/61.3 & 24.5/56.6 \\
SFT$\to$GRPO (N) & 41.3/77.0 & 21.7/61.8 & 21.3/58.8 & 28.2/71.7 \\
\midrule
\multicolumn{5}{@{}l}{\textit{Qwen3-1.7B-Base}} \\
Base & 36.7/71.3 & 15.7/47.2 & 20.8/57.1 & 21.1/60.4 \\
GRPO & 40.7/74.2 & 17.9/54.9 & 23.3/55.5 & 23.3/61.3 \\
\bottomrule
\end{tabular}
\caption{OlympiadBench pass@1 / pass@32 (\%) by subject under \plainp. Alg.\ is algebra, Comb.\ is combinatorics, Geom.\ is geometry, and Num.\ is number theory.}
\label{tab:olympiad-sub}
\end{table}

\section{Per-Problem Analyses}
\label{app:perproblem}

The pass@$k$ curves average over problems. This section looks at individual problems to show how RL changes the distribution of answers, using Qwen2.5-Math-1.5B under \plainp{} unless noted.

\subsection{Every Problem at Once}

\begin{figure}[ht]
\centering
\includegraphics[width=\columnwidth]{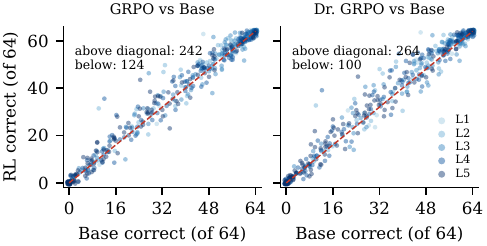}
\caption{Every MATH-500 problem under \plainp: correct answers out of 64 for the RL model against the base model (jittered; color shows the MATH level).}
\label{fig:scatter}
\end{figure}

Figure~\ref{fig:scatter} plots, for every MATH-500 problem, the number of correct answers out of 64 for the RL model against the base model. The points hug the diagonal, with about twice as many slightly above it as below. For these runs, RL mostly changes how often a problem is solved, with few changes in whether it is solved at all.

\subsection{Gains by the Base Model's Own Success Rate}

Table~\ref{tab:bins-plain} bins problems by the base model's success over all 64 answers and reports each model's mean success rate. These bins select on the same answers that define the base model's rate, so they overstate the gain at low base success and understate it at high base success; we report them because they are the usual way to draw this curve. Table~\ref{tab:splithalf} repeats the analysis with the split-half design of Section~\ref{sec:where}, for both assignments of the two halves. The two assignments agree: the gain is near zero where the base model never succeeds, largest at intermediate success, and about $+1$ to $+2$ points at the top.

\begin{table}[ht]
\centering
\small
\setlength{\tabcolsep}{3pt}
\begin{tabular}{@{}lrrrrrr@{}}
\toprule
Base bin & $n$ & Base & GRPO & Dr.~GRPO & GRPO$>$ & Dr.$>$ \\
\midrule
0/64 & 34 & 0.0 & 0.1 & 0.3 & 9\% & 18\% \\
1--3/64 & 25 & 2.8 & 3.2 & 3.8 & 44\% & 64\% \\
4--16/64 & 69 & 15.8 & 18.6 & 18.6 & 59\% & 55\% \\
17--48/64 & 146 & 53.4 & 56.8 & 57.9 & 66\% & 68\% \\
49--64/64 & 226 & 92.6 & 93.4 & 94.0 & 40\% & 46\% \\
\bottomrule
\end{tabular}
\caption{Mean success rate (\%) by the base model's success over the same 64 answers, under \plainp. The last two columns give the share of problems on which each RL model exceeds the base rate.}
\label{tab:bins-plain}
\end{table}

\begin{table}[ht]
\centering
\small
\setlength{\tabcolsep}{2.5pt}
\begin{tabular}{@{}lrll@{}}
\toprule
Bin (of 32) & $n$ & GRPO $-$ held out & Dr.~GRPO $-$ held out \\
\midrule
\multicolumn{4}{@{}l}{\emph{Bins from the first half}} \\
0 & 42 & $-0.1$\ci{-0.4}{+0.3} & $-0.2$\ci{-0.7}{+0.2} \\
1 & 9 & $+0.0$\ci{-2.8}{+2.1} & $+0.0$\ci{-2.1}{+1.7} \\
2--8 & 77 & $+2.2$\ci{+0.3}{+4.1} & $+1.5$\ci{-0.4}{+3.5} \\
9--24 & 150 & $+3.6$\ci{+2.1}{+5.1} & $+4.3$\ci{+2.8}{+5.9} \\
25--32 & 222 & $+1.2$\ci{+0.6}{+1.9} & $+1.9$\ci{+1.2}{+2.6} \\
\midrule
\multicolumn{4}{@{}l}{\emph{Bins from the second half}} \\
0 & 46 & $-0.1$\ci{-0.7}{+0.4} & $+0.2$\ci{-0.5}{+0.9} \\
1 & 12 & $-1.0$\ci{-3.1}{+1.0} & $+2.1$\ci{+0.5}{+3.6} \\
2--8 & 67 & $+2.1$\ci{+0.0}{+4.4} & $+3.5$\ci{+1.1}{+6.2} \\
9--24 & 156 & $+3.2$\ci{+1.8}{+4.7} & $+4.3$\ci{+2.8}{+6.0} \\
25--32 & 219 & $+0.9$\ci{+0.3}{+1.4} & $+1.4$\ci{+0.7}{+2.1} \\
\bottomrule
\end{tabular}
\caption{Split-half gains (points, 95\% intervals over the problems in each bin). Problems are binned by the base model's correct answers in one half of its 64 answers; gains are measured against the base model's other half, on the same answer indices for every model.}
\label{tab:splithalf}
\end{table}

Under \chatp, the same binning looks very different, which illustrates how the prompt changes the picture (Table~\ref{tab:bins-chat}). There, RL appears to raise success on 84--94\% of the problems that the base model solves at least 4 times, and even on a third of the problems that the base model never solves; most of these apparent gains come from the base model's truncated answers. SFT shows the opposite profile under \chatp: it helps rarely solved problems (from 2.9\% to 27.0\% at 1--3 of 64) and hurts the most reliably solved ones (from 86.1\% to 71.6\% at 49--64 of 64). The two recipes shift success rates differently across the bins.

\begin{table}[ht]
\centering
\small
\setlength{\tabcolsep}{3pt}
\begin{tabular}{@{}lrrrrr@{}}
\toprule
Base bin & $n$ & Base & SFT & GRPO & Dr.~GRPO \\
\midrule
0/64 & 34 & 0.0 & 9.1 & 9.7 & 10.3 \\
1--3/64 & 46 & 2.9 & 27.0 & 30.5 & 32.4 \\
4--16/64 & 143 & 15.3 & 40.8 & 52.1 & 54.1 \\
17--48/64 & 228 & 47.9 & 48.5 & 75.9 & 78.0 \\
49--64/64 & 49 & 86.1 & 71.6 & 94.9 & 96.8 \\
\bottomrule
\end{tabular}
\caption{Mean success rate (\%) by the base model's success under \chatp, where the base model truncates 35\% of its answers. Bins and rates use the same 64 answers.}
\label{tab:bins-chat}
\end{table}

\subsection{Majority Vote and Answer Diversity}

Table~\ref{tab:majk} gives maj@$k$ at every $k$ under \plainp. RL's maj@64 lead is $+1.0$\ci{-0.6}{+2.4} points for GRPO and $+1.4$\ci{-0.4}{+3.2} for Dr.~GRPO, and RL's pass@1 still falls 16 points below the base model's maj@64. A single RL answer is therefore much less reliable than the base model's majority vote, which puts the size of the RL gain in context. Table~\ref{tab:diversity} measures answer diversity. Under \plainp, RL barely reduces the number of distinct final answers, and on problems that no model solves, all models remain scattered. Under \chatp, RL appears to concentrate answers much more strongly (from 13.6 to 9.9--11.2 distinct answers), again because the base model's truncated answers inflate its apparent diversity.

\begin{table}[ht]
\centering
\small
\setlength{\tabcolsep}{3pt}
\begin{tabular}{@{}lrrrrrrr@{}}
\toprule
Model & 1 & 2 & 4 & 8 & 16 & 32 & 64 \\
\midrule
Base & 59.8 & 61.9 & 68.8 & 73.2 & 75.8 & 76.8 & 77.8 \\
GRPO & 61.7 & 63.5 & 70.1 & 74.2 & 76.7 & 77.8 & 78.8 \\
Dr.~GRPO & 61.7 & 64.3 & 70.6 & 74.0 & 76.7 & 78.1 & 79.2 \\
\bottomrule
\end{tabular}
\caption{MATH-500 maj@$k$ (\%) under \plainp. For $k<64$, values average 40 random subsets of $k$ answers.}
\label{tab:majk}
\end{table}

\begin{table}[ht]
\centering
\small
\setlength{\tabcolsep}{1.2pt}
\begin{tabular}{@{}llrrrr@{}}
\toprule
Prompt & Model & Distinct & Entropy & Top share & Distinct, unsolved \\
\midrule
\plainp & Base & 11.0 & 1.74 & 65\% & 27.8 \\
& GRPO & 10.6 & 1.67 & 67\% & 25.1 \\
& Dr.~GRPO & 10.3 & 1.64 & 67\% & 27.1 \\
\midrule
\chatp & Base & 13.6 & 2.15 & 56\% & 24.4 \\
& SFT & 19.5 & 2.75 & 48\% & 40.7 \\
& GRPO & 11.2 & 1.69 & 67\% & 28.2 \\
& Dr.~GRPO & 9.9 & 1.54 & 69\% & 27.7 \\
\bottomrule
\end{tabular}
\caption{Answer diversity over 64 answers per MATH-500 problem: distinct final answers, entropy of the answer distribution (bits), share of the most common answer, and distinct answers on problems the model never solves.}
\label{tab:diversity}
\end{table}

\subsection{Problems Gained and Lost}

Under \plainp, GRPO newly solves 3 problems, each with one correct answer out of 64, and loses 3 problems that the base model solved one or two times. Dr.~GRPO newly solves 6 problems with one or two correct answers each and loses 3. Of the 500 problems, 461 are solved by all three models and 28 by none, and zero problems jump from rarely solved ($\le 3/64$) by the base model to usually solved ($\ge 32/64$) by either RL model. Under \chatp, by contrast, 16 problems make this $\le 3/64 \to \ge 32/64$ jump for both GRPO and Dr.~GRPO, and GRPO appears to solve 11 problems that the base model never solves (4 of which truncated 94--98\% of base answers), which shows how the template can create the appearance of new abilities.

\section{SFT Data and the SFT-versus-RL Comparison}
\label{app:sftdata}

Section~\ref{sec:sft} reports that the comparison between SFT and RL depends on the SFT data. Table~\ref{tab:recipes} gives the three recipes on both training sets, and Table~\ref{tab:reversal} gives the paired differences.

\begin{table}[ht]
\centering
\small
\setlength{\tabcolsep}{3pt}
\begin{tabular}{@{}lll@{}}
\toprule
Recipe & Trained on MATH & Trained on NuminaMath \\
\midrule
SFT & 44.0 / 66.4; 67.1 & 66.2 / 82.6; 80.0 \\
GRPO from Base & \textbf{61.9 / 80.4; 71.5} & 59.2 / 80.8; 65.1 \\
SFT$\to$GRPO & 47.2 / 67.0; 70.1 & \textbf{69.2 / 85.4; 81.1} \\
\bottomrule
\end{tabular}
\caption{The same three recipes on both training sets under \chatp: MATH-500 avg@4 / pass@4 and GSM8K avg@4 (\%).}
\label{tab:recipes}
\end{table}

\begin{table}[htb]
\centering
\small
\setlength{\tabcolsep}{1.2pt}
\begin{tabular}{@{}lll@{}}
\toprule
Contrast & MATH & NuminaMath \\
\midrule
GRPO$-$Base (\chatp) & $+27.2$\ci{+24.0}{+30.4} & $+24.4$\ci{+21.3}{+27.5} \\
GRPO$-$Base (\plainp) & $+0.1$\ci{-1.4}{+1.6} & $-0.1$\ci{-1.1}{+1.1} \\
SFT$\to$GRPO$-$SFT & $+3.2$\ci{+1.3}{+5.1} & $+3.0$\ci{+1.1}{+5.0} \\
GRPO$-$SFT & $+17.9$\ci{+15.2}{+20.8} & $-7.1$\ci{-9.8}{-4.5} \\
SFT$\to$GRPO$-$GRPO & $-14.7$\ci{-17.8}{-11.7} & $+10.1$\ci{+7.5}{+12.8} \\
\bottomrule
\end{tabular}
\caption{Paired MATH-500 avg@4 differences (points) on both training sets, under \chatp{} unless noted. The last two rows reverse sign between the training sets. Under \plainp, GRPO $-$ SFT is $+16.6$\ci{+13.8}{+19.6} on MATH and $-2.1$\ci{-4.8}{+0.6} on NuminaMath, which 64 answers per problem resolve to $-3.9$\ci{-5.7}{-2.2}; and SFT$\to$GRPO $-$ GRPO is $-13.7$\ci{-16.6}{-10.9} on MATH and $+4.6$\ci{+1.9}{+7.1} on NuminaMath.}
\label{tab:reversal}
\end{table}

Three observations follow from these tables. First, GRPO from the base model is insensitive to the training set: it lands within 3 points of the same MATH-500 level from either set, and under \plainp{} it lands on the base model from either set. Second, SFT is very sensitive to its data: it moves by 22 points on MATH-500 between the two sets, so the sign of every SFT-versus-RL comparison depends on which data SFT used. Third, the RL increment on top of SFT is about the same on both sets, $+2.9$\ci{+1.0}{+4.9} and $+2.5$\ci{+1.0}{+4.0} points under \plainp. The final level therefore follows the SFT starting point more than the RL increment.

The long solutions also change how the models write. SFT on NuminaMath produces answers with a median of 450 tokens, against 140 for SFT on MATH, and it keeps the hard-level gains that MATH SFT loses: its level-5 accuracy under \chatp{} is 38.1\%, against 18.7\% for MATH SFT and 25.6\% for the base model. SFT$\to$GRPO on NuminaMath reaches 44.6\% on level~5, the highest of any model in the study. NuminaMath's solutions were reformatted by a stronger model, so this SFT is partly distillation; paraphrased test overlap and pretraining exposure to its public sources cannot be excluded, although exact 13-word overlaps were removed.

GRPO on NuminaMath is weaker than GRPO on MATH on GSM8K under \chatp{} (65.1\% and 67.2\% for two runs, against 71.5\% and 69.2\%). About half of this gap is format: 5.6\% of its GSM8K answers end without a box, often in GSM8K's own answer style, and 4.6\% are truncated. Under \plainp, the gap shrinks to 1--2 points.

\section{Sources of Variation}
\label{app:variation}

Section~\ref{sec:noise} reports that changing the seed or the GPU type moves results by 1--2 points, about as much as changing the algorithm. This section shows how we separated these sources and what the evaluation itself contributes.

\paragraph{Evaluation repeatability.} Repeating an evaluation with the same model and settings changes little. Three evaluations of the base model and two independently trained SFT adapters agree within 0.2 points at avg@4 and 0.7 points at pass@4 (Table~\ref{tab:repro}). The remaining variation comes from batching nondeterminism in vLLM and, for SFT, from GPU nondeterminism in training.

\begin{table}[ht]
\centering
\small
\setlength{\tabcolsep}{3pt}
\begin{tabular}{@{}lll@{}}
\toprule
Repeat & Base, MATH-500 & SFT, MATH-500 \\
\midrule
1 & 34.75 / 64.8 & not reported \\
2 & 34.75 / 65.0 & 43.95 / 66.4 \\
3 & 34.55 / 64.6 & 44.15 / 66.4 \\
\bottomrule
\end{tabular}
\caption{Repeated evaluations under \chatp{} (avg@4 / pass@4, \%). The two SFT rows are separately trained adapters with the same seed.}
\label{tab:repro}
\end{table}

\paragraph{Training seed.} A second GRPO seed changes the LoRA initialization, the order of training problems, and the rollout sampling seed. The avg@4 comparison also changes the evaluation seed from 0 to 1. The combined change moves MATH-500 accuracy by $-1.8$\ci{-3.5}{-0.2} points and GSM8K by $-2.2$\ci{-3.3}{-1.1} points under \chatp; under \plainp, both seeds lie on the base model. Even an identical configuration run twice is not bit-reproducible: two runs of Qwen3 GRPO with the same seed diverge from the first step, and their final accuracies differ by up to 1.6 points.

\begin{figure}[ht]
\centering
\includegraphics[width=\columnwidth]{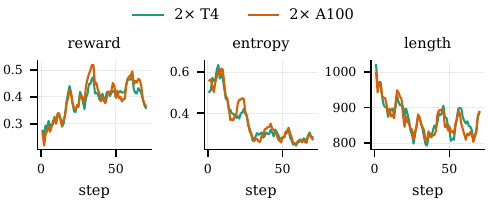}
\caption{The same GRPO run (NuminaMath, seed 0) on two T4 and two A100 GPUs: reward, entropy, and response length per step (5-step moving average).}
\label{fig:hardware}
\end{figure}

\paragraph{Hardware.} We repeated GRPO on NuminaMath with seed 0 on two A100 GPUs, with the same code, library versions, data, hyperparameters, GPU count, and sampling seeds. The two runs differ by $+1.1$\ci{-0.7}{+2.8} points on MATH-500 and $+2.1$\ci{+1.1}{+3.1} on GSM8K, about the size of the seed effect. The sampled rollouts and trajectories diverge across the two GPU types, even though reward, entropy, and length curves overlap closely (Figure~\ref{fig:hardware}).

\paragraph{Token-identical answers.} The evaluation seeds each problem's sampler with the sampling seed plus the problem's index, so two models evaluated with the same seed draw the same random numbers. Under \plainp, 29--49\% of the answers of the MATH-trained RL models and 57--73\% of the NuminaMath-trained GRPO runs are token-identical to the base model's answer with the same seed; for every SFT-initialized model, the share is 0\%. The adapters are applied, since the same models' answers under \chatp{} differ from their answers under \plainp. We read this as a sign that a short LoRA RL run changes behavior mainly under its training prompt, an observation rather than a claim, since only two prompts were tested.

\section{Entropy and Regularization}
\label{app:entropy}

\begin{figure}[ht]
\centering
\includegraphics[width=\columnwidth]{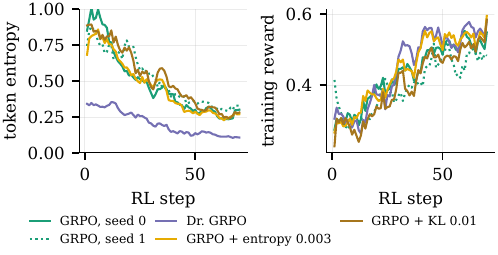}
\caption{Training-time policy entropy and reward under \chatp{} (5-step moving average). Dr.~GRPO uses a fixed-width denominator for entropy aggregation.}
\label{fig:entropy}
\end{figure}

The comparable GRPO and RLOO policy-entropy trajectories fall quickly (Figure~\ref{fig:entropy}). For GRPO, entropy falls from about 0.9 nats per token to 0.27--0.31 within 70 steps, and RLOO follows the same course (0.78 to 0.29). The reported value for Dr.~GRPO ends at 0.11, but it is not directly comparable because Dr.~GRPO aggregates per-answer token sums by the fixed limit of 1,536 tokens. Two caveats shape how this curve should be read. First, under \chatp{} the base model starts with inflated entropy, because many of its answers contain off-topic text after the solution; part of the early drop is the disappearance of that text. Second, training-time entropy averages each answer's per-token entropy over answers, so short answers weigh more than in a pooled per-token average.

We tested whether light regularization slows the collapse and preserves coverage. An entropy bonus of 0.003 and a KL penalty of 0.01 end at 0.253 and 0.262, slightly below the two unregularized GRPO seeds (0.267--0.309). With an entropy bonus of 0.01, entropy falls from 0.88 to 0.31, close to the final value of the second unregularized seed (Table~\ref{tab:reg}). The KL penalty slows the decline in the middle of training (0.53 against 0.43 at steps 31--40) but not by the end, and the measured KL to the base model stays at 0.003. Under \plainp, the three regularized models reach pass@64 of 93.0\%, 93.4\%, and 92.8\%, against the base model's 93.2\%, with differences of $-0.2$\ci{-1.4}{+1.0}, $+0.2$\ci{-0.8}{+1.2}, and $-0.4$\ci{-1.4}{+0.6} points.

\begin{table}[htb]
\centering
\small
\setlength{\tabcolsep}{2.8pt}
\begin{tabular}{@{}lrrrr@{}}
\toprule
Run & Ent. & \chatp{} & \plainp{} & p@64 \\
\midrule
GRPO, seed 0 & 0.267 & 61.9 & 61.6 & 93.2 \\
GRPO, seed 1 & 0.309 & 60.1 & 61.4 & 93.2 \\
Dr.~GRPO & 0.111 & 63.2 & 63.0 & 93.8 \\
GRPO + ent.\ 0.003 & 0.253 & 61.9 & 63.3 & 93.0 \\
GRPO + ent.\ 0.01 & 0.310 & 61.5 & 62.5 & 93.4 \\
GRPO + KL 0.01 & 0.262 & 61.2 & 62.1 & 92.8 \\
\bottomrule
\end{tabular}
\caption{Regularized GRPO on MATH. Ent.\ is mean steps 61--70 entropy (nats/token; Dr.~GRPO uses a different aggregation and is not comparable). MATH-500 avg@4 under \chatp{} and \plainp{}, and pass@64 (p@64) under \plainp{}, in \%.}
\label{tab:reg}
\end{table}

The tested coefficients produce small changes relative to the unregularized runs. The comparison covers two entropy coefficients, one KL coefficient, and one seed per regularized configuration.

\section{Screen for a Second Model Family}
\label{app:screen}

A claim about RLVR in general would need a non-Qwen model family. Before training any such model, we fixed a screen: the base model had to reach at least 15\% MATH-500 pass@1 and produce a readable box in at least 85\% of its answers, because RL with a binary correctness reward needs a base model that solves a useful share of problems in a gradable format.

Llama-3.2-3B~\citep{meta2024llama32}, the candidate that fit our hardware, failed this screen in every format we tried (Table~\ref{tab:llama}). Under \plainp, 36.5\% of its answers ended at once, and most of the rest continued the problem as web text, such as forum comment threads, repeated questions, or rating widgets. A zero-shot problem--solution format and the four-shot prompt of \citet{lewkowycz2022minerva} removed most empty answers and raised pass@1, but even the four-shot prompt stayed at 5.1\%, with a best-of-four score of 14.4\%. Its answers in that format were coherent but mostly wrong, which shows that the failure is not a numerical problem of 16-bit inference. Llama-3.2-3B also generated about four times fewer tokens per second than Qwen2.5-Math-1.5B on our hardware, which would have made RL several times more expensive.

\begin{table}[ht]
\centering
\small
\setlength{\tabcolsep}{3pt}
\begin{tabular}{@{}lrrrr@{}}
\toprule
Measure & \plainp & Zero-shot & Four-shot & Required \\
\midrule
pass@1 (\%) & 0.6 & 2.1 & 5.1 & $\ge$15 \\
Readable box (\%) & 11.0 & 31.2 & 61.9 & $\ge$85 \\
Empty answers (\%) & 36.5 & 16.3 & 0.0 & none set \\
\bottomrule
\end{tabular}
\caption{Screen of Llama-3.2-3B base on MATH-500. The zero-shot format wraps \plainp{} in ``Problem:'' and ``Solution:'' markers; the four-shot format uses four solved MATH training problems.}
\label{tab:llama}
\end{table}

Two further candidates did not enter. The general Qwen2.5-1.5B base model passed the screen under \plainp{} (48.0\%) but collapsed under the chat template (1.8\%, with 88\% of its answers truncated), and as a second Qwen model it would not have added a family. Gemma-2-2B could not run, because vLLM refuses Gemma-2 in 16-bit floating point for numerical stability and the T4 GPU has no bfloat16 support. Qwen3-1.7B-Base therefore serves as a second model, not a second family, and our claims are restricted accordingly.

\section{Checks on the Training Code}
\label{app:failed}

RL training combines a trainer, a separate program that samples answers, and an automatic grader. A fault in any of them can distort the reward without causing an error message. We therefore made three checks: (i)~after each update, the program that samples answers uses the new weights and not the base model's; (ii)~an answer with a malformed box receives reward 0 and does not stop the run, and we read a random sample of graded answers by hand; and (iii)~the accuracy of the sampled answers moves away from the base model's within the first several steps. All reported checkpoints pass every check under the pinned software stack in Table~\ref{tab:config}.

\section{Statistical Procedures}
\label{app:stats}

This section defines each statistic used in the paper, to document how reported intervals were computed.

\paragraph{Paired bootstrap over problems.} For a difference between two models (or two prompts) on one benchmark, one bootstrap draw samples problems with replacement, and the same sampled problem indices are used for both models. We use 2,000 draws with random seed 0 (4,000 for the \plainp{} comparisons with 4 answers per problem) and report percentile endpoints. The resampling unit is the problem, not the answer, because answers to one problem are correlated. These intervals quantify problem-level variation conditional on the evaluated checkpoints and sampled outputs.

\paragraph{Pass@$k$ and maj@$k$.} Pass@$k$ uses the unbiased estimator of Equation~\ref{eq:passk} for each problem and averages over problems. Maj@$k$ groups the $k$ draws by extracted answer and skips missing extractions. We choose the most frequent answer, breaking frequency ties by first occurrence, and give credit if a majority of the selected group's draws were graded correct. A set with no extracted answer scores zero. For $k<64$, we average over 40 sampled subsets of size $k$.

\paragraph{Split-half bins.} Let $c^{(1)}_x$ and $c^{(2)}_x$ be the base model's correct counts on problem $x$ in its first and second 32 answers. A problem enters bin $b$ by $c^{(1)}_x$, and its base rate is $c^{(2)}_x/32$. For an RL model, the rate uses the same 32 answer indices as the held-out half; pairing keeps the evaluation indices aligned across models in these runs. The analysis is then repeated with the halves swapped. This design prevents the regression to the mean that occurs when one set of answers both selects a bin and estimates the base rate within it.

\paragraph{Interpretation.} Pointwise intervals quantify variation across problems. Differences across independently trained runs help assess sensitivity to training. Comparisons across algorithms using the same base and data show consistency across recipes and share sources of uncertainty.

\end{document}